%% file: iclr2027_conference.tex
\documentclass{article} % For LaTeX2e
\usepackage{iclr2027_conference,times}

\input{math_commands.tex}

\usepackage{hyperref}
\usepackage{url}
\usepackage{amssymb}
\usepackage{booktabs}
\usepackage{graphicx}
\usepackage{multirow}
\usepackage{subcaption}
\usepackage{wrapfig}
\usepackage{algorithm}
\usepackage{algpseudocode}
\usepackage[table]{xcolor}

\title{The Value of Training Data Is Not Static: Optimization-Aware Adaptive Selection for Multimodal Instruction Tuning}

\author{
 Xinhao Zhong$^1$ \quad \textbf{Jiaxin Hong}$^1$ \quad Junhao Li$^1$ \quad Yuxia Qiao$^1$  \quad  \textbf{Bin Chen}$^{1,2}$\thanks{Corresponding Author.}  \\
$^1$Harbin Institute of Technology, Shenzhen \quad $^2$Peng Cheng Laboratory\\
}

\iclrfinalcopy % Uncomment for camera-ready version, but NOT for submission.
\begin{document}

\maketitle

\input{section/abstract}

\input{section/introduction}

\input{section/related}

\input{section/method}

\input{section/experiement}

\input{section/conclusion}

\bibliography{iclr2027_conference}
\bibliographystyle{iclr2027_conference}

\appendix
\input{section/appendix}

\end{document}

%% file: math_commands.tex
\usepackage{amsmath,amsfonts,bm}

\def\eqref#1{equation~\ref{#1}}
\def\1{\bm{1}}

\DeclareMathAlphabet{\mathsfit}{\encodingdefault}{\sfdefault}{m}{sl}
\SetMathAlphabet{\mathsfit}{bold}{\encodingdefault}{\sfdefault}{bx}{n}

%% file: section/abstract.tex
\begin{abstract}
    Multimodal instruction tuning relies on large‑scale image‑text datasets, making effective data selection critical for improving training efficiency. Existing approaches mostly adopt static offline scoring or measure visual dependence at inference time, yet these metrics cannot directly quantify how a training example’s gradient update will benefit the current evolving multimodal model. To address this gap, we propose \textbf{DOVAS}, a region‑based dynamic data‑allocation framework that combines offline visual‑evidence scoring with online optimizer‑aligned utility estimation. DOVAS first partitions the instruction corpus into fixed, semantically stratified regions. During training, it periodically re‑weights regional sampling probabilities by estimating the predicted impact of candidate optimizer updates without modifying region membership. This design lets the model draw adaptively useful training data throughout the optimization trajectory. Experiments on standard multimodal instruction‑tuning benchmarks demonstrate that DOVAS consistently outperforms competitive static data‑selection baselines. Using only half of the full‑data training compute budget, it surpasses the performance of full‑dataset training across multiple model families. These results demonstrate that the training‑time value of multimodal samples is not a static intrinsic property but depends on model state and optimizer dynamics.
\end{abstract}

%% file: section/introduction.tex
\section{Introduction}
\label{sec:introduction}

\begin{wrapfigure}{r}{0.55\textwidth}
    \centering
    \includegraphics[width=\linewidth]{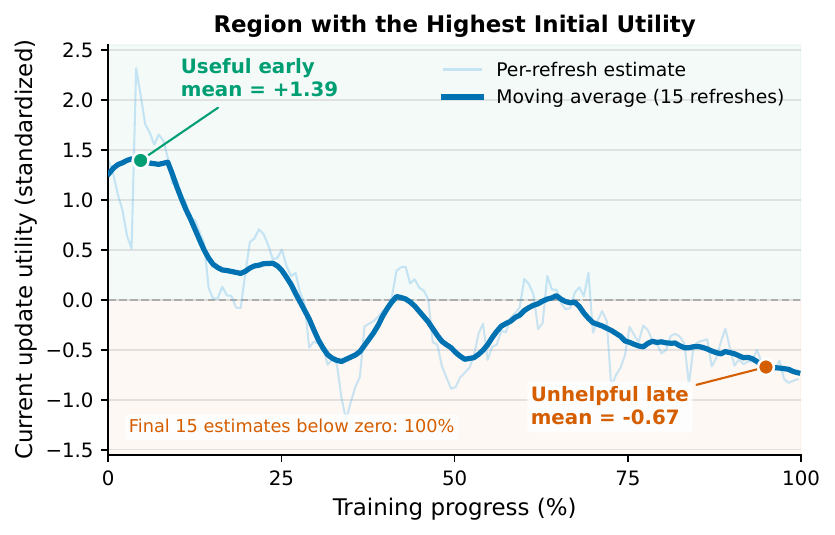}
    \caption{\textbf{A region's relative utility changes during training.}
    The region with the highest initial utility falls below the regional
    average later in training. Values are standardized across regions and
    smoothed; a negative value indicates lower relative utility, not
    necessarily a harmful update. Its membership remains fixed.}
    \label{fig:utility_staleness}
    \vspace{-1em}
\end{wrapfigure}

Visual instruction tuning trains multimodal large language models (MLLMs)
to follow instructions about images, enabling visual question answering,
grounded conversation, and compositional reasoning
\citep{liu2023visual,dai2023instructblip,bai2023qwen,zhu2024minigpt}.
Larger instruction datasets increase training cost, but do not always yield
proportional gains \citep{liu2024improved,zhao2023svit,xu2024vision}.
They can contain repetitive tasks, questions answerable without the image,
and responses weakly supported by visual evidence. Selecting useful examples
from these collections is important for efficient training.

Static data selection methods use offline metrics to organize the instruction
pool and select a fixed training subset. Selection criteria include quality
and preference scores
\citep{wei2023instructiongpt,chen2024your,huang2025align2llava,wu2026dose,dong2026once}.
Other methods consider diversity, task influence, or cross-modal alignment
\citep{lee2024concept,safaei2025filter,yan2026coido,wu2026scalselect,liu2025less,wu2024icons,naharas2025data}.
Recent approaches also measure visual dependence
\citep{lee2026selective,dong2026visnec}. However, restricting training to a small
subset limits coverage, while repeated reuse can lead to diminishing returns
or overfitting. More fundamentally, an offline assessment cannot track how
the value of that subset changes during training.
Figure~\ref{fig:utility_staleness} illustrates this issue: a region favored
early in training becomes less valuable relative to others later. This
observation motivates adapting the training distribution as the model learns.

Dynamic methods incorporate model-dependent losses, learning progress, or
optimizer-aware utility estimates into data selection
\citep{mindermann2022prioritized,chen2023skill,evans2024data,wang2026opus}.
These methods need to repeatedly rank candidate examples with the current model, creating a trade-off between frequent
adaptation and selection cost \citep{evans2024data,wang2026opus}. Moreover,
the design of scoring objective is equally important. In visual instruction
tuning under dynamic training data pools, a lower answer loss does not always reveal whether an update improves the
use of image evidence or merely strengthens predictions available from the
text. An adaptive selector should assess both answer
improvement and the advantage of the correct image over missing or incorrect
images, while keeping the cost of reassessment within the training budget. 

To address these issues, we introduce \textbf{D}ynamic
\textbf{O}ptimization-aligned \textbf{V}isual d\textbf{A}ta
\textbf{S}election (DOVAS), which dynamically estimates the value of updates
from fixed, semantically stratified evidence regions using proxy objectives
under different visual specific conditions. Before
training, we group instructions by semantics and partition them using answer
compatibility, visual gain, and correct-image specificity scores. During
training, we estimate how a candidate optimizer update from each region
would change the objectives on samples. These
estimates determine how often each region is sampled, while its membership
stays fixed. The model therefore receives a fine-grained, state-dependent training mixture without repeatedly rebuilding the subset or changing the underlying region boundaries. Across the evaluated datasets and models, DOVAS improves
aggregate performance over the compared selection baselines and matches or
exceeds full-data performance. 

Our contributions are as follows.
\begin{itemize}
    \item We identify a central limitation of existing multimodal data selection.
    Scores computed before training describe data under a fixed model state,
    but do not determine whether the resulting updates remain useful to the
    evolving target model.

    \item We introduce DOVAS, a dynamic multimodal data selection framework
    that fixes semantically stratified evidence regions offline and reallocates
    their sampling probabilities using the current model and optimizer states.
    This separation combines stable data boundaries with fine-grained dynamic
    control of the training mixture.

    \item We evaluate DOVAS against full-data training and strong static
    selection methods across a broad set of multimodal tasks. The results
    demonstrate improved performance and training efficiency, and provide a
    new perspective on how data selection can interact with the learning
    dynamics of MLLMs.
\end{itemize}

%% file: section/related.tex
\section{Related Work}
\label{sec:related_work}

\subsection{Visual Instruction Tuning}

Multimodal models connect visual encoders to language models through learned
interfaces. Flamingo inserts cross-attention layers into a frozen language
model, while BLIP-2 maps visual features to a frozen language model through
a Querying Transformer \citep{alayrac2022flamingo,li2023blip}. LLaVA trains
a lightweight projection module and fine-tunes on visual instructions
generated by a language model \citep{liu2023visual}. MiniGPT-4 and InstructBLIP
show how instruction tuning improves visual dialogue and generalization
across vision-language tasks
\citep{zhu2024minigpt,dai2023instructblip,zhong2026lemur}.
Subsequent work broadens supervision: SVIT adds complex reasoning
\citep{zhao2023svit}, Otter supports multi-turn interaction \citep{li2025otter},
Vision-Flan collects human-labeled instructions across tasks \citep{xu2024vision},
and LLaVA-1.5 combines public datasets \citep{liu2024improved}. Qwen-VL extends
capabilities to localization and text-rich images \citep{bai2023qwen}.
Together, these efforts improve capability through the source, coverage, and
composition of instruction data.
Our work studies how to allocate an existing instruction pool as training
progresses.

\subsection{Data Selection}

Data selection improves efficiency by prioritizing useful supervision. DSIR
matches a target text distribution through importance resampling
\citep{xie2023data}. For visual instruction tuning, InstructionGPT-4,
Self-Filter, Align$^2$LLaVA, and DOSE assess quality, difficulty, preference,
or image-text alignment
\citep{wei2023instructiongpt,chen2024your,huang2025align2llava,wu2026dose}.
Once-For-All learns selectors reusable across data pools and models
\citep{dong2026once}, while coverage-based
methods preserve representative images, concept diversity, or
representation subspaces
\citep{lee2024concept,safaei2025filter,yan2026coido,wu2026scalselect}.
These approaches emphasize the properties and coverage of selected data.

Optimization-based methods assess learnability or relations among skills and
examples, as in loss-based selection, Skill-It, and JEST
\citep{mindermann2022prioritized,chen2023skill,evans2024data}. LESS measures
optimizer-aware gradient similarity to target examples, and OPUS estimates update utility during
pretraining \citep{xia2024less,wang2026opus}. For visual instruction tuning,
TIVE and ICONS estimate task influence, while XMAS uses a proxy model's
cross-modal alignment trajectories \citep{liu2025less,wu2024icons,naharas2025data}.

VIG and VisNec measure how much images reduce predictive uncertainty
\citep{lee2026selective,dong2026visnec}. Such visual-dependence scores do not
directly measure how training updates affect other examples. Building on
these signals and optimizer-aware selection, DOVAS fixes semantically
stratified evidence regions offline and adjusts their sampling probabilities
using estimated update effects on answer and visual counterfactual objectives.
The partition remains unchanged while allocation adapts to the target model.

%% file: section/method.tex
\section{Method}
\label{sec:method}

\begin{figure}[t]
    \centering
    % Replace the placeholder by adding image/dovas_pipeline.pdf.
    \IfFileExists{image/DOVAS_Pipeline_Editable.pdf}{%
        \includegraphics[width=\linewidth]{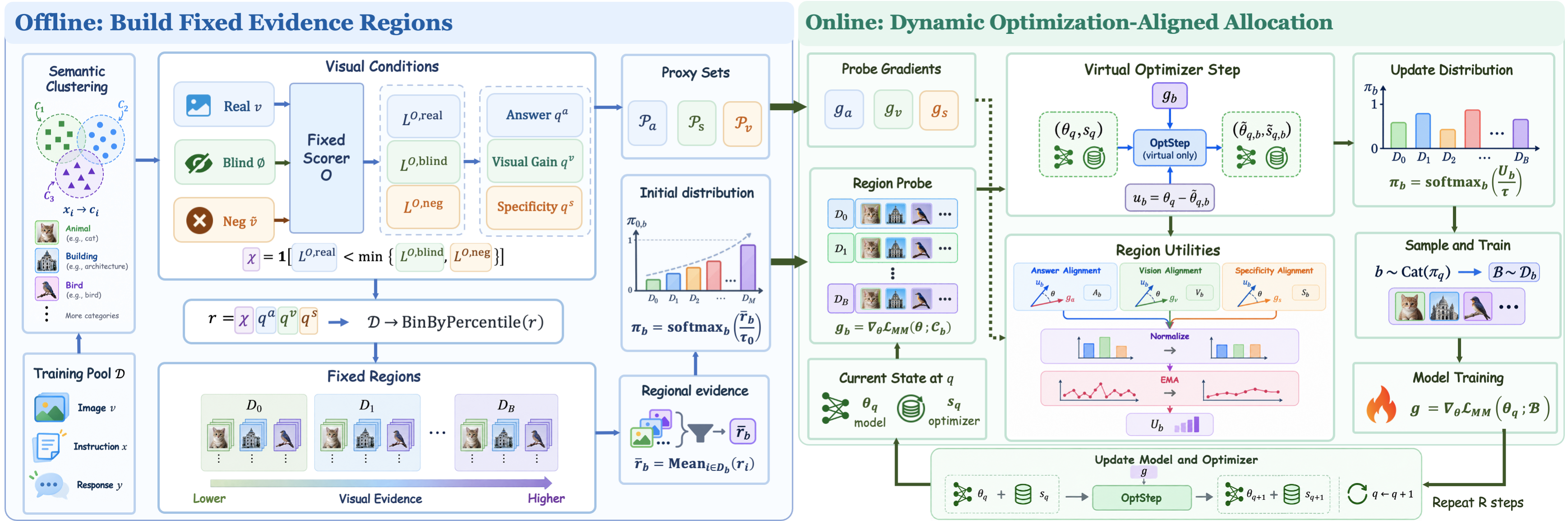}%
    }{%
        \fbox{\parbox[c][1.2cm][c]{0.94\linewidth}{\centering Pipeline figure}}%
    }
    \caption{\textbf{DOVAS pipeline.} Offline preparation fixes the evidence
    regions and proxy pools. Online allocation estimates regional update
    utility using answer and visual counterfactual objectives, then
    standardizes and smooths these estimates to update sampling probabilities.
    Virtual updates are discarded; sampled training batches update the model.}
    \label{fig:dovas_pipeline}
    \vspace{-1em}
\end{figure}

Figure~\ref{fig:dovas_pipeline} summarizes DOVAS. Offline scoring organizes
the data into fixed evidence regions within semantic clusters and constructs
held-out proxy pools. During training, we use regional probes and the current
optimizer state to estimate update utility on these proxies. The estimates
guide sampling for the next training block, and this process repeats as the
model learns.

\subsection{Preliminaries}
\label{sec:preliminaries}

Visual instruction tuning uses a dataset
$\mathcal{D}=\{(v_i,x_i,y_i)\}_{i=1}^{N}$, where $v_i$ is an image, $x_i$ is
an instruction, and $y_i=(y_{i,1},\ldots,y_{i,T_i})$ is the target response.
A vision encoder and cross-modal connector provide visual tokens to an
autoregressive language model
\citep{liu2023visual,dai2023instructblip,liu2024improved}. Teacher forcing
supervises only response tokens, masking image and instruction labels:
\begin{equation}
    \ell_{\mathrm{MM}}(\theta;v_i,x_i,y_i)
    = -\frac{1}{T_i}\sum_{t=1}^{T_i}
    \log p_{\theta}(y_{i,t}\mid v_i,x_i,y_{i,<t}).
    \label{eq:vit_loss}
\end{equation}
For a mini-batch $\mathcal{B}$, the training objective is
$\mathcal{L}_{\mathrm{MM}}(\theta;\mathcal{B})=
|\mathcal{B}|^{-1}\sum_{i\in\mathcal{B}}\ell_{\mathrm{MM}}(\theta;v_i,x_i,y_i)$.
Starting from an aligned checkpoint, we train the connector and language
model, denoted by $\theta$, while freezing the visual encoder. For batch $\mathcal{B}_k$,
$g_k=\nabla_{\theta}\mathcal{L}_{\mathrm{MM}}(\theta_k;\mathcal{B}_k)$ denotes
the training gradient and $s_k$ the optimizer state. The update is
\begin{equation}
    (\theta_{k+1},s_{k+1})
    = \operatorname{Opt}(\theta_k,s_k,g_k).
    \label{eq:optimizer_update}
\end{equation}
DOVAS keeps the model, loss, and optimizer unchanged. It partitions the
training pool into fixed regions and adjusts their sampling probabilities
as training progresses.

\subsection{Offline Multimodal Signals}
\label{sec:offline_signals}

DOVAS groups instructions into semantic clusters using a pretrained text
encoder; $c_i$ denotes sample $i$'s cluster. Scores are compared within
clusters to account for differences in instruction intent. Before training,
a fixed multimodal scorer $O$ evaluates each sample with its original image,
without an image, and with a semantically matched negative image:
\begin{align}
    L_i^{O,\mathrm{real}}
    &= \ell_{\mathrm{MM}}(O;v_i,x_i,y_i),\nonumber\\
    L_i^{O,\mathrm{blind}}
    &= \ell_{\mathrm{MM}}(O;\varnothing,x_i,y_i),\nonumber\\
    L_i^{O,\mathrm{neg}}
    &= \ell_{\mathrm{MM}}(O;\tilde v_i,x_i,y_i).
    \label{eq:offline_losses}
\end{align}
The blind condition keeps the instruction and response unchanged. To select
the negative image $\tilde v_i$, we search within $c_i$ for similar
instructions with different images and non-overlapping answers. A pair is
retained only when swapping its images in both directions increases the
corresponding response loss.

Based on these losses, the real-image loss measures answer compatibility,
$\Delta_i^v=L_i^{O,\mathrm{blind}}-L_i^{O,\mathrm{real}}$ measures visual
gain, and $\Delta_i^s=L_i^{O,\mathrm{neg}}-L_i^{O,\mathrm{real}}$ measures
specificity to the correct image. Since their scales vary across instruction
types, we convert the three measurements into percentile scores within each
semantic cluster
\begin{equation}
    q_i^a
    =1-\operatorname{Percentile}_{c_i}(L_i^{O,\mathrm{real}}),
    \qquad
    q_i^v
    =\operatorname{Percentile}_{c_i}(\Delta_i^v),
    \qquad
    q_i^s
    =\operatorname{Percentile}_{c_i}(\Delta_i^s).
    \label{eq:offline_percentiles}
\end{equation}
Higher $q_i^a$, $q_i^v$, and $q_i^s$ indicate stronger answer compatibility,
visual gain, and correct-image specificity, respectively.

\subsection{Static Partition of the Training Pool}
\label{sec:static_partition}

We first require the correct image to give a lower response loss than
either counterfactual input:
\begin{equation}
    \chi_i=
    \mathbf{1}\!\left[
    L_i^{O,\mathrm{real}}
    <\min\!\left\{L_i^{O,\mathrm{blind}},L_i^{O,\mathrm{neg}}\right\}
    \right].
    \label{eq:real_image_condition}
\end{equation}
The sample-level evidence score combines this condition with the three scores:
\begin{equation}
    r_i=\chi_i q_i^a q_i^v q_i^s.
    \label{eq:evidence_prior}
\end{equation}
This product gives a high value only when the sample receives strong evidence
from all three measurements. Samples that do not satisfy the real-image
condition form a separate region within each semantic cluster. The remaining
samples are divided into $M$ equal-frequency regions according to $r_i$. Let
$\operatorname{Percentile}_{c_i,\chi=1}(r_i)$ denote the percentile of $r_i$
among samples satisfying $\chi_i=1$ in cluster $c_i$. The region index is
\begin{equation}
    b_i=
    \begin{cases}
        0, & \chi_i=0,\\
        1+\min\!\left\{M-1,
        \left\lfloor M\operatorname{Percentile}_{c_i,\chi=1}
        (r_i)\right\rfloor\right\}, & \chi_i=1,
    \end{cases}
    \qquad
    \mathcal{D}_b=\{i:b_i=b\}.
    \label{eq:evidence_regions}
\end{equation}
The boundaries remain fixed during training, giving each region a comparable
evidence range across semantic clusters. Its mean evidence score is
\begin{equation}
    \bar r_b=\frac{1}{|\mathcal{D}_b|}
    \sum_{i\in\mathcal{D}_b}r_i.
    \label{eq:regional_evidence}
\end{equation}
The first training block uses an initial allocation obtained with a softmax
over the regional scores
\begin{equation}
    \pi_{0,b}=\operatorname{softmax}_b
    \!\left(\bar{\mathbf r}/\tau_0\right),
    \label{eq:initial_region_prior}
\end{equation}
where $\tau_0$ controls the concentration of the initial distribution. We keep
the original update-token share $\rho_c$ of each semantic cluster to preserve
semantic coverage. We also reserve held-out proxy pools stratified by semantic
cluster and evidence region. Samples with high $q_i^a$, $q_i^v$, and $q_i^s$
form $\mathcal{P}_a$, $\mathcal{P}_v$, and $\mathcal{P}_s$, respectively, with
$\mathcal{P}_s$ restricted to verified negative pairs. These samples are drawn
only from the training pool and excluded from parameter training. The fixed
regions and proxy pools remain fixed throughout training and define the common
reference used to compare training states. At each allocation refresh, we draw
mini-batches from these pools to estimate the proxy gradients.

\subsection{Dynamic Optimization-Aligned Allocation}
\label{sec:dynamic_allocation}

\paragraph{Dynamic visual objectives.}
DOVAS refreshes regional sampling probabilities every $R$ optimizer steps
after the initial block. At refresh $q$, let $\theta_q$ and $s_q$ denote the
model and optimizer states. Using the losses in
Equation~\ref{eq:offline_losses} with $\theta_q$ in place of the offline scorer
$O$, we define the objectives over the fixed proxy pools as
\begin{align}
    J_a(\theta_q)
    &=\frac{1}{|\mathcal{P}_a|}
    \sum_{i\in\mathcal{P}_a}L_i^{\theta_q,\mathrm{real}},
    \label{eq:answer_proxy_objective}\\
    J_v(\theta_q)
    &=\frac{1}{|\mathcal{P}_v|}
    \sum_{i\in\mathcal{P}_v}
    \left(L_i^{\theta_q,\mathrm{real}}
    -L_i^{\theta_q,\mathrm{blind}}\right),
    \label{eq:visual_proxy_objective}\\
    J_s(\theta_q)
    &=\frac{1}{|\mathcal{P}_s|}
    \sum_{i\in\mathcal{P}_s}
    \left(L_i^{\theta_q,\mathrm{real}}
    -L_i^{\theta_q,\mathrm{neg}}\right).
    \label{eq:specificity_proxy_objective}
\end{align}
The answer objective measures the response loss with the correct image. The
visual objective measures the loss difference between the real and blind
conditions, while the specificity objective measures the difference between
the real and negative conditions. A smaller difference indicates a stronger
preference for the correct image. These objectives are used only to obtain
local gradient directions, so no additional margin or nonlinear transformation
is required.

We estimate these gradients using a newly drawn proxy mini-batch
$\mathcal{Q}_x^{(q)}\subset\mathcal{P}_x$ for each objective
$x\in\{a,v,s\}$ at refresh $q$. Let $\ell_x(\theta;i)$ denote the
corresponding per-example summand in the pool objectives above. The sampled
objective and its stochastic gradient are
\begin{equation}
    \widehat J_x^{(q)}(\theta)
    =\frac{1}{|\mathcal{Q}_x^{(q)}|}
    \sum_{i\in\mathcal{Q}_x^{(q)}}\ell_x(\theta;i),
    \qquad
    g_x^{(q)}=\nabla_\theta\widehat J_x^{(q)}(\theta_q).
    \label{eq:sampled_proxy_gradient}
\end{equation}
The default mini-batch size is $|\mathcal{Q}_x^{(q)}|=16$ per objective
per refresh; this is not the size of $\mathcal{P}_x$. Each sampled gradient
is shared across all regional utility evaluations at the same refresh.

\paragraph{Optimizer-aligned update utility.}
To estimate the effect of training on a region, we draw a probe batch
$\mathcal{C}_b^{(q)}\subset\mathcal{D}_b$ with semantic stratification and
compute its standard instruction-tuning gradient
\begin{equation}
    g_b^{(q)}=
    \nabla_\theta
    \mathcal{L}_{\mathrm{MM}}
    (\theta_q;\mathcal{C}_b^{(q)}).
    \label{eq:region_probe_gradient}
\end{equation}
Raw gradient similarity does not capture how the optimizer transforms a
candidate gradient. We therefore apply one virtual optimizer step to each
region gradient using a copy of the current state $s_q$
\begin{equation}
    (\theta_{q,b}^{+},s_{q,b}^{+})
    =\operatorname{Opt}(\theta_q,s_q,g_b^{(q)}),
    \qquad
    u_b^{(q)}=\theta_q-\theta_{q,b}^{+}.
    \label{eq:virtual_optimizer_update}
\end{equation}
The virtual step is discarded after measuring $u_b^{(q)}$ and does not change
the model or optimizer. It uses the same optimizer state, learning rates, and
update rule as training. We then define three regional update utilities
\begin{equation}
    A_b^{(q)}=\langle u_b^{(q)},g_a^{(q)}\rangle,
    \quad
    V_b^{(q)}=\langle u_b^{(q)},g_v^{(q)}\rangle,
    \quad
    S_b^{(q)}=\langle u_b^{(q)},g_s^{(q)}\rangle.
    \label{eq:regional_utilities}
\end{equation}
Since $\theta_{q,b}^{+}=\theta_q-u_b^{(q)}$, first-order expansion gives
$J(\theta_{q,b}^{+})\approx
J(\theta_q)-\langle u_b^{(q)},\nabla J(\theta_q)\rangle$. Using
$g_x^{(q)}$ in place of the full-pool gradient gives a stochastic estimate
of this first-order improvement. A positive utility predicts a reduction in
the sampled proxy objective; agreement with the full pool depends on
mini-batch estimation error. These objectives are allocation proxies and
do not guarantee improvements in visual grounding.

\paragraph{Dynamic region allocation.}
The three utility families can have different scales. At each refresh, we
standardize each family across regions using its mean $\mu_X^{(q)}$ and
standard deviation $\sigma_X^{(q)}$
\begin{equation}
    Z_{X,b}^{(q)}=
    \frac{X_b^{(q)}-\mu_X^{(q)}}{\sigma_X^{(q)}},
    \qquad X\in\{A,V,S\}.
    \label{eq:utility_standardization}
\end{equation}
We smooth the standardized utilities across consecutive refreshes
\begin{equation}
    \widehat X_b^{(q)}=
    \beta\widehat X_b^{(q-1)}
    +(1-\beta)Z_{X,b}^{(q)},
    \qquad X\in\{A,V,S\},\quad q>1.
    \label{eq:utility_calibration}
\end{equation}
At the first refresh, $\widehat X_b^{(1)}=Z_{X,b}^{(1)}$. We combine the three
utilities and update the region distribution as
\begin{equation}
    U_b^{(q)}=
    \widehat A_b^{(q)}+
    \widehat V_b^{(q)}+
    \widehat S_b^{(q)},
    \qquad
    \pi_b^{(q)}=
    \operatorname{softmax}_b\!\left(
    U_b^{(q)}/\tau\right).
    \label{eq:dynamic_region_allocation}
\end{equation}
The initial distribution $\pi_0$ is used only before the first refresh. After
that, the temperature $\tau$ controls how strongly the measured utilities
change the allocation. Thus, the offline partition supplies a fixed structural
constraint, while $\pi^{(q)}$ provides fine-grained control of the training
mixture as the model and optimizer evolve. An optimization interpretation of
the allocation rule under fixed measured utilities is provided in
Appendix~\ref{app:theoretical_analysis}.

For the following $R$ updates, we first sample a region according to
$\pi^{(q)}$. Within the selected region, each batch follows the original
semantic-cluster shares $\rho_c$, and samples are drawn uniformly from the
corresponding region--cluster cell
\begin{equation}
    i\sim\operatorname{Uniform}
    \!\left(\mathcal{D}_b\cap\mathcal{D}_c\right).
    \label{eq:within_cell_sampling}
\end{equation}
Here $\mathcal{D}_c=\{i:c_i=c\}$ denotes the samples in semantic cluster $c$.
The region distribution controls which evidence levels receive more updates,
while $\rho_c$ preserves semantic coverage. Uniform sampling within each cell
avoids introducing an additional static preference after the region has been
selected.
The model is updated with the standard loss in
Equation~\ref{eq:vit_loss}.

%% file: section/experiement.tex
\section{Experiments}
\label{sec:experiments}

\subsection{Experimental Setup}

\paragraph{Datasets and Models.}
We conduct experiments on LLaVA-665K \citep{liu2024improved} and
Vision-Flan-186K \citep{xu2024vision}. LLaVA-665K contains approximately 665K
multimodal instructions drawn from a compact mixture of visual question
answering, reasoning, grounding, OCR, and conversation tasks.
Vision-Flan-186K contains 186K examples from 191 tasks and provides a more
diverse task distribution with fewer examples per task. 

We use Qwen3.5-9B \citep{qwen3.5} as the scoring model for computing the
visual contrast metrics. We use LLaVA-v1.5-7B \citep{liu2024improved} as the
primary model for comparison with existing selection methods. We further
evaluate Qwen2.5-VL-7B and
Qwen3.5-4B \citep{qwen3.5} to examine whether the
method remains effective across model families
and scales. 

\paragraph{Compute budget.}
We define the online compute budget to include parameter training and
online selection, using the FLOP accounting in
Appendix~\ref{app:compute_accounting}. Unless otherwise stated, selection
methods use a cap of $B=0.5C_{\mathrm{full}}$, where $C_{\mathrm{full}}$ is
the training compute of the full-data baseline for the same dataset and
target model. Offline annotation and preparation are excluded for all
methods. Online-selection costs are charged against this cap, so methods
may perform different numbers of parameter updates under the same online
budget.

\subsection{Main Results}

Tables~\ref{tab:main_results_llava665k} and
\ref{tab:main_results_visionflan186k} compare DOVAS with full-data training and
existing selection methods, including OPUS, on the two instruction-tuning
datasets. DOVAS combines fixed evidence regions with optimizer-aligned
allocation guided by answer and visual counterfactual objectives. The main
comparison evaluates this complete design.

DOVAS exceeds full-data aggregate performance on both datasets under the
stated online compute cap, with a larger relative gain on Vision-Flan-186K.
DOVAS-Static freezes the initialized region distribution throughout training.
Its aggregate performance exceeds random selection, supporting the evidence
scores as an allocation prior. DOVAS further improves over this fixed prior
on both datasets. These results support the evaluated dynamic allocation
design, while the objective and estimator ablations distinguish the signals
responsible for its gains.

\begin{table*}[t]
    \centering
    \caption{Overall performance on LLaVA-665K using LLaVA-v1.5-7B with
    full-parameter fine-tuning. All selection methods use a matched online
    compute budget equal to 50\% of that used for full-data training, while
    Full Data uses the entire training set. Offline annotation and
    preparation are excluded. Rel. is the mean of
    benchmark-wise performance normalized by Full Data. The best result in
    each column is shown in bold.}
    \label{tab:main_results_llava665k}
    \setlength{\tabcolsep}{3.2pt}
    \renewcommand{\arraystretch}{1.08}
    \resizebox{\textwidth}{!}{%
    \begin{tabular}{l*{11}{c}}
        \toprule
        Method & VQAv2 & GQA & LLaVA-W & SQA-I & TextVQA & MME-P &
        MMB-EN & MMB-CN & POPE & MM-Vet & Rel. \\
        \midrule
        Full Data & 78.5 & 62.0 & 65.4 & 66.8 & 58.2 & 1510.7 & 64.3 & 58.3 & 85.9 & 31.1 & 100.0\% \\
        Random & 74.5 & 56.3 & 58.8 & 67.8 & 56.2 & 1423.2 & 62.3 & 54.1 & 85.4 & 31.7 & 95.9\% \\
        \midrule
        Self-Filter & 74.6 & 55.9 & 63.1 & 64.2 & 52.9 & 1399.8 & 53.3 & 48.8 & 86.9 & 29.7 & 92.5\% \\
        EL2N & 76.8 & 57.2 & 61.1 & 67.5 & 51.4 & 1429.3 & 61.1 & 51.1 & 83.2 & 31.1 & 94.7\% \\
        TypiClust & 77.2 & 59.9 & 63.3 & 64.4 & 54.5 & 1422.3 & 63.5 & 56.9 & 85.2 & 31.3 & 97.2\% \\
        IFD & 75.8 & 57.4 & 62.1 & 66.7 & 52.5 & 1355.3 & 58.5 & 51.8 & 88.0 & 28.2 & 93.7\% \\
        PreSel & 76.3 & 59.1 & 62.6 & \textbf{71.0} & 54.9 & 1459.8 & 63.9 & 55.9 & 85.6 & 32.3 & 98.4\% \\
        XMAS & 75.4 & 61.3 & 60.3 & 67.5 & 54.4 & 1479.4 & 63.8 & 53.2 & 87.4 & \textbf{32.5} & 97.6\% \\
        COINCIDE & 76.4 & 58.4 & 65.1 & 69.0 & 54.7 & 1441.2 & 60.8 & 53.9 & 86.9 & 28.9 & 96.5\% \\
        CLIP-Score & 74.5 & 56.9 & 61.8 & 66.8 & 54.8 & 1423.5 & 54.9 & 52.1 & 85.9 & 31.1 & 94.4\% \\
        CoIDO & 75.9 & 61.1 & 64.9 & 67.2 & 57.7 & 1442.2 & 63.5 & 55.2 & 87.1 & 30.9 & 98.4\% \\
        ICONS & 76.9 & 61.1 & 64.5 & 67.9 & 54.9 & 1446.2 & 62.9 & 55.8 & \textbf{88.5} & 30.2 & 98.1\% \\
        ScalSelect & 76.9 & 61.7 & 62.9 & 66.1 & 58.1 & 1489.9 & 62.9 & 56.7 & 85.0 & 31.2 & 98.5\% \\
        DOSE & 75.7 & 61.1 & 62.9 & 64.9 & 57.0 & 1479.6 & 61.9 & 57.2 & 83.9 & 31.0 & 97.6\% \\
        Once-For-All & 77.1 & 60.9 & 64.4 & 65.7 & 56.9 & 1502.9 & 62.9 & 56.8 & 86.2 & 31.1 & 98.6\% \\
        TIVE & 76.8 & 60.9 & 63.9 & 64.8 & 58.1 & 1482.5 & 62.9 & 56.8 & 82.9 & 31.1 & 98.0\% \\
        OPUS & 75.6 & 61.2 & 64.1 & 64.6 & 59.0 & 1471.4 & 62.5 & 57.1 & 83.2 & 30.6 & 97.9\% \\
        VIG & 77.8 & 61.2 & 65.2 & 66.0 & 58.3 & 1494.7 & 64.2 & 57.1 & 86.1 & 30.9 & 99.3\% \\
        VisNec & 78.0 & 59.2 & 66.8 & 69.4 & 56.2 & 1460.9 & 64.2 & \textbf{59.3} & 86.9 & 32.2 & 100.0\% \\
        \midrule
        \rowcolor{gray!15}
        DOVAS-Static & 76.9 & 62.4 & 65.9 & 66.1 & 57.9 & 1497.6 & 63.1 & 56.6 & 84.0 & 31.3 & 99.1\% \\
        \rowcolor{gray!15}
        \textbf{DOVAS} & \textbf{78.9} & \textbf{63.0} & \textbf{69.2} & 65.8 & \textbf{59.4} & \textbf{1511.1} & \textbf{65.2} & \textbf{59.3} & 86.7 & 30.7 & \textbf{101.1\%} \\
        \bottomrule
    \end{tabular}%
    }
    \vspace{-1em}
\end{table*}

\begin{table*}[t]
    \centering
    \caption{Overall performance on Vision-Flan-186K using LLaVA-v1.5-7B with
    full-parameter fine-tuning. All selection methods use a matched online
    compute budget equal to 50\% of that used for full-data training, while
    Full Data uses the entire training set. Offline annotation and
    preparation are excluded. Rel. is the mean of
    benchmark-wise performance normalized by Full Data. The best result in
    each column is shown in bold.}
    \label{tab:main_results_visionflan186k}
    \setlength{\tabcolsep}{3.2pt}
    \renewcommand{\arraystretch}{1.08}
    \resizebox{\textwidth}{!}{%
    \begin{tabular}{l*{11}{c}}
        \toprule
        Method & VQAv2 & GQA & LLaVA-W & SQA-I & TextVQA & MME-P &
        MMB-EN & MMB-CN & POPE & MM-Vet & Rel. \\
        \midrule
        Full Data & 70.4 & 47.3 & 38.6 & 57.8 & 40.5 & 1272.6 & 55.8 & 50.7 & 86.3 & 28.9 & 100.0\% \\
        Random & 67.5 & 43.8 & 36.2 & 63.9 & 40.8 & 1280.9 & 44.9 & 45.5 & 83.3 & 29.7 & 96.4\% \\
        \midrule
        Self-Filter & 66.1 & 44.6 & 34.9 & 61.1 & 45.9 & 1310.5 & 45.4 & 45.4 & 81.8 & 26.7 & 95.9\% \\
        EL2N & 66.1 & 44.2 & 34.3 & 64.6 & 47.0 & 1312.4 & 46.8 & 39.9 & 80.0 & 28.5 & 96.1\% \\
        TypiClust & 67.0 & 44.4 & 33.9 & 61.7 & 40.8 & 1249.6 & 34.5 & 47.7 & 84.4 & 30.5 & 94.2\% \\
        IFD & 66.8 & 43.9 & 33.4 & 62.2 & 46.4 & 1265.5 & 33.2 & 43.7 & 86.7 & 29.5 & 94.4\% \\
        PreSel & 64.5 & 41.9 & 42.9 & 61.9 & 42.1 & 1244.2 & 50.9 & 48.1 & 83.5 & 31.1 & 99.1\% \\
        XMAS & 67.1 & 51.2 & 37.5 & 61.1 & 45.4 & 1189.7 & 53.4 & 46.7 & 76.9 & 24.8 & 97.5\% \\
        COINCIDE & 67.4 & 45.4 & 37.9 & 65.8 & 35.5 & 1212.4 & 51.3 & 50.6 & 84.8 & 29.2 & 97.8\% \\
        CLIP-Score & 63.6 & 43.4 & 33.9 & 64.9 & 44.3 & 1157.4 & 41.2 & 46.9 & 82.9 & 29.2 & 94.6\% \\
        CoIDO & 66.5 & 47.2 & 41.1 & \textbf{66.9} & 45.3 & 1297.1 & 52.5 & 48.5 & 84.1 & 29.9 & 102.1\% \\
        ICONS & 65.4 & 48.7 & 37.6 & 62.1 & \textbf{47.3} & 1254.2 & 53.1 & 46.5 & 81.9 & 29.7 & 100.1\% \\
        ScalSelect & 68.3 & 47.6 & 37.7 & 58.2 & 41.4 & 1269.7 & 55.4 & 51.1 & 85.2 & 28.7 & 99.6\% \\
        DOSE & 67.4 & 46.6 & 37.6 & 55.3 & 40.2 & 1274.2 & 54.5 & 51.7 & 84.7 & 29.5 & 98.7\% \\
        Once-For-All & 71.2 & 49.4 & 39.7 & 58.7 & 42.4 & 1298.5 & 57.4 & 52.1 & 91.5 & 29.8 & 103.1\% \\
        TIVE & 69.8 & 46.5 & 36.9 & 57.5 & 41.4 & 1258.6 & 56.3 & 49.7 & 82.9 & 29.9 & 99.2\% \\
        OPUS & 72.5 & 49.5 & 42.0 & 60.7 & 43.4 & 1337.2 & 58.1 & 53.1 & 90.3 & 29.7 & 105.0\% \\
        VIG & 73.1 & 49.8 & 41.1 & 59.7 & 43.7 & 1341.5 & 58.4 & 52.6 & 92.2 & 30.1 & 105.2\% \\
        VisNec & 69.8 & \textbf{53.0} & 39.4 & 62.6 & 42.3 & \textbf{1384.9} & 60.1 & 51.2 & 85.2 & 31.0 & 105.0\% \\
        \midrule
        \rowcolor{gray!15}
        DOVAS-Static & 74.2 & 51.5 & 42.8 & 60.9 & 43.5 & 1356.1 & 57.9 & 55.1 & 91.5 & 30.6 & 106.9\% \\
        \rowcolor{gray!15}
        \textbf{DOVAS} & \textbf{76.5} & 52.0 & \textbf{44.5} & 61.7 & 45.1 & 1378.1 & \textbf{61.1} & \textbf{55.7} & \textbf{94.0} & \textbf{31.4} & \textbf{109.7\%} \\
        \bottomrule
    \end{tabular}%
    }
\end{table*}

\subsection{Generalization Ability}

To examine whether DOVAS depends on a particular model architecture or
capability level, we further evaluate it on Qwen2.5-VL-7B and Qwen3.5-4B. Both
models are fine-tuned on LLaVA-665K under the same experimental setting used in
the main experiments. Together with the primary LLaVA-v1.5-7B results, this
evaluation covers different model families and capability levels. We apply the
same partitioning and allocation procedure without introducing model-specific
selection rules. As shown in Table~\ref{tab:cross_model_results}, random
sampling loses overall performance under the reduced budget, whereas DOVAS
improves both models over their respective full-data baselines using only 50\%
of the online compute budget used for full-data training. The improvement is
also observed across most
individual tasks rather than being driven by a single benchmark. These results
show that DOVAS is not tied to LLaVA or a specific model capacity, and the online utilities adapt the sampling distribution to the current target model and optimizer.

\begin{table*}[t]
    \centering
    \caption{Cross-model generalization on LLaVA-665K with full-parameter
    fine-tuning. The best result within each model block is shown in bold.}
    \label{tab:cross_model_results}
    \setlength{\tabcolsep}{2.6pt}
    \renewcommand{\arraystretch}{1.08}
    \resizebox{\textwidth}{!}{%
    \begin{tabular}{ll*{11}{c}}
        \toprule
        Model & Method & VQAv2 & GQA & LLaVA-W & SQA-I & TextVQA & MME-P &
        MMB-EN & MMB-CN & POPE & MM-Vet & Rel. \\
        \midrule
        \multirow{3}{*}{Qwen2.5-VL-7B}
        & Full & 83.5 & 64.3 & 78.3 & 77.5 & 79.2 & 1631.2 & 82.4 & 78.7 & 87.6 & 52.3 & 100.0\% \\
        & Random & 82.5 & 62.1 & 77.6 & 76.6 & 79.3 & 1558.4 & 80.3 & 75.1 & 84.2 & 48.4 & 97.1\% \\
        \rowcolor{gray!15}
        \cellcolor{white} & \textbf{DOVAS} & \textbf{83.8} & \textbf{65.1} & \textbf{80.5} & \textbf{78.5} & \textbf{81.8} & \textbf{1652.3} & \textbf{85.5} & \textbf{81.2} & \textbf{87.8} & \textbf{56.4} & \textbf{102.5\%} \\
        \midrule
        \multirow{3}{*}{Qwen3.5-4B}
        & Full & 81.4 & 62.1 & 85.1 & 87.4 & 81.9 & 1731.2 & 84.8 & 83.6 & \textbf{87.9} & \textbf{59.1} & 100.0\% \\
        & Random & 78.2 & 60.1 & 82.2 & 84.9 & 78.1 & 1681.5 & 82.9 & 82.1 & 87.2 & 56.7 & 97.0\% \\
        \rowcolor{gray!15}
        \cellcolor{white} & \textbf{DOVAS} & \textbf{82.7} & \textbf{62.5} & \textbf{87.2} & \textbf{91.0} & \textbf{84.4} & \textbf{1754.8} & \textbf{86.1} & \textbf{84.9} & 86.2 & 58.3 & \textbf{101.3\%} \\
        \bottomrule
    \end{tabular}%
    }
\end{table*}

\subsection{Ablation Study}

\subsubsection{Incremental Contribution of Visual Counterfactual Objectives}

\textbf{Visual counterfactual objectives improve over answer-only dynamic
allocation.} Table~\ref{tab:visual_metric_components} compares three dynamic
allocators that use the same fixed evidence regions and optimizer-aligned
update estimation, but differ in the proxy objectives that guide allocation.
The answer-only baseline uses $A$ to favor updates predicted to reduce
real-image answer loss. We then add $V$, which compares the real image with
the blind condition, followed by $S$, which compares the real image with a
matched negative image. Here $A$, $V$, and $S$ abbreviate the regional
utilities $A_b^{(q)}$, $V_b^{(q)}$, and $S_b^{(q)}$.
Answer-only dynamic allocation remains below DOVAS-Static in aggregate on
Vision-Flan, whereas adding the visual counterfactual objectives reverses
this ordering. Within this framework, changing the distribution alone is
insufficient; the objectives guiding allocation also matter. Appendices~\ref{app:region_construction}, \ref{app:average_mixture}, and
\ref{app:optimizer_alignment_ablation} examine the partition, the average
fixed mixture, and the raw-gradient alternative; diagnostics and repeated
runs appear in Appendices~\ref{app:utility_visual_diagnostics} and
\ref{app:training_repeatability}.

\begin{table*}[t]
    \centering
    \caption{\textbf{Visual counterfactual objectives add value beyond
    answer-only dynamic allocation.} Results on Vision-Flan-186K using
    LLaVA-v1.5-7B. All rows use dynamic allocation with the same fixed evidence
    regions and optimizer-aligned update estimation. Rows cumulatively add
    the real--blind ($V$) and real--negative ($S$) objectives to the answer-only
    baseline ($A$); the final row is full DOVAS. The best result in each
    column is shown in bold.}
    \label{tab:visual_metric_components}
    \setlength{\tabcolsep}{3.2pt}
    \renewcommand{\arraystretch}{1.08}
    \resizebox{\textwidth}{!}{%
    \begin{tabular}{l*{11}{c}}
        \toprule
        Allocation objectives & VQAv2 & GQA & LLaVA-W & SQA-I & TextVQA & MME-P &
        MMB-EN & MMB-CN & POPE & MM-Vet & Rel. \\
        \midrule
        \shortstack[l]{Answer-only\\($A$)} & 74.4 & 50.1 & 41.9 & 60.7 & 44.0 & 1351.8 & 57.1 & 54.4 & 92.4 & 29.9 & 106.0\% \\
        \shortstack[l]{+ Real vs.\ blind\\($A+V$)} & 75.8 & 51.4 & 43.7 & 60.4 & 44.1 & 1361.6 & 59.7 & 54.9 & 92.8 & 30.9 & 108.0\% \\
        \rowcolor{gray!15}
        \shortstack[l]{+ Real vs.\ negative\\($A+V+S$; DOVAS)} & \textbf{76.5} & \textbf{52.0} & \textbf{44.5} & \textbf{61.7} & \textbf{45.1} & \textbf{1378.1} & \textbf{61.1} & \textbf{55.7} & \textbf{94.0} & \textbf{31.4} & \textbf{109.7\%} \\
        \bottomrule
    \end{tabular}%
    }
\end{table*}

\begin{figure*}[t]
    \centering
    \begin{subfigure}[t]{0.325\textwidth}
        \centering
        \includegraphics[width=\linewidth]{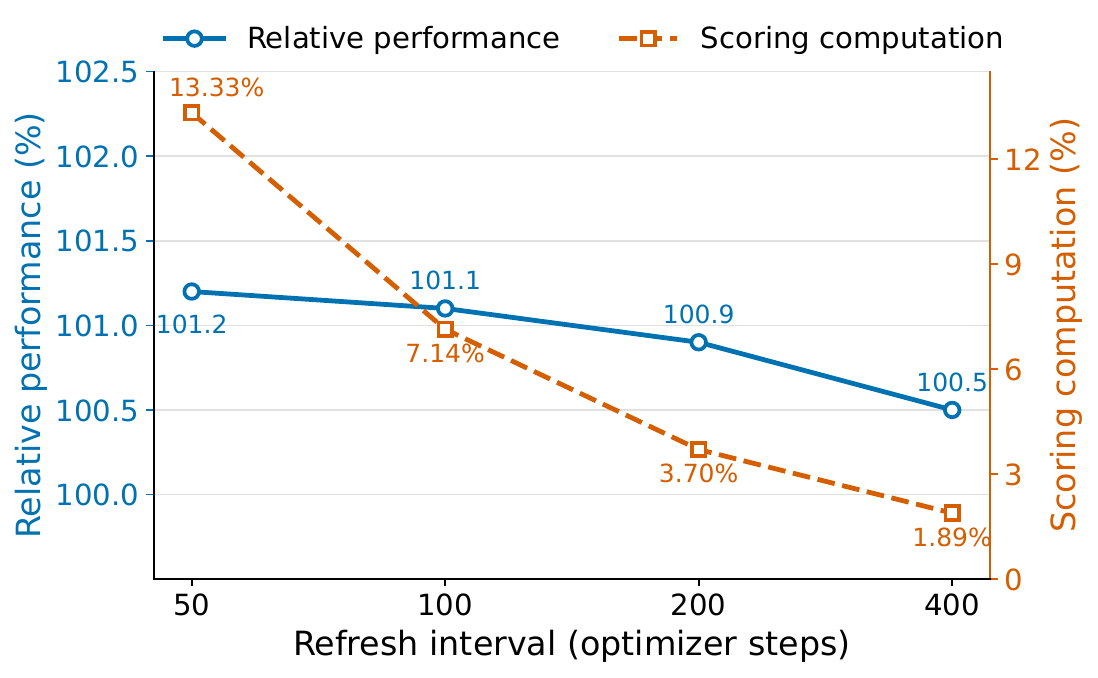}
        \caption{Allocation refresh interval.}
        \label{fig:refresh_interval_tradeoff}
    \end{subfigure}\hfill
    \begin{subfigure}[t]{0.325\textwidth}
        \centering
        \includegraphics[width=\linewidth]{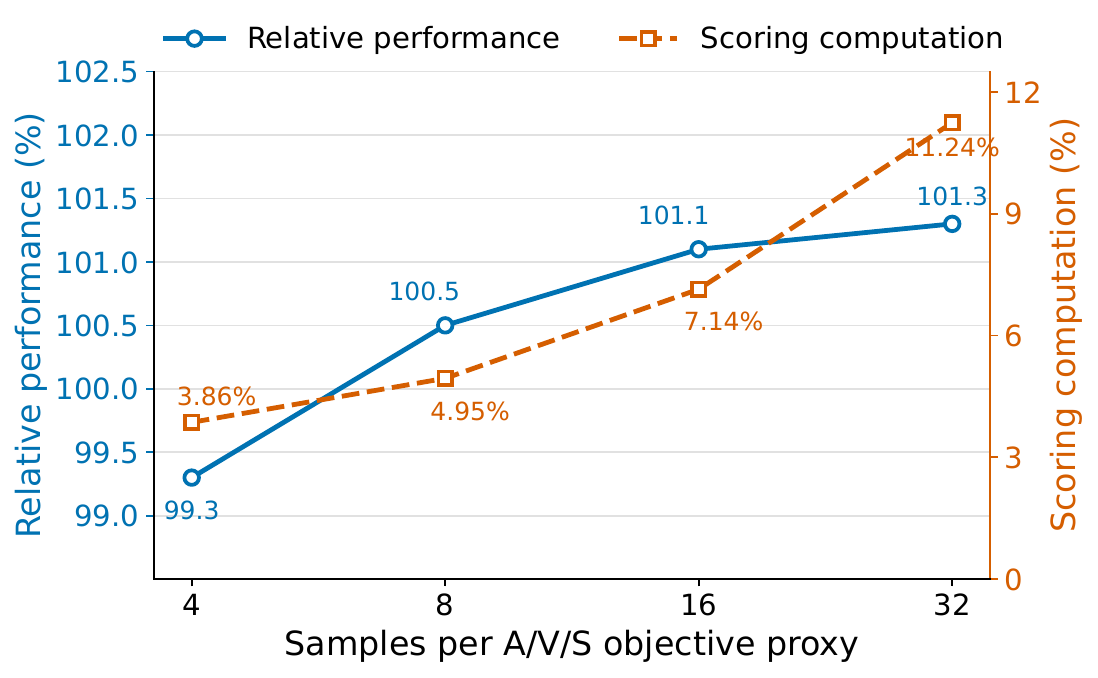}
        \caption{Proxy mini-batch size per refresh.}
        \label{fig:proxy_sample_tradeoff}
    \end{subfigure}\hfill
    \begin{subfigure}[t]{0.325\textwidth}
        \centering
        \includegraphics[width=\linewidth]{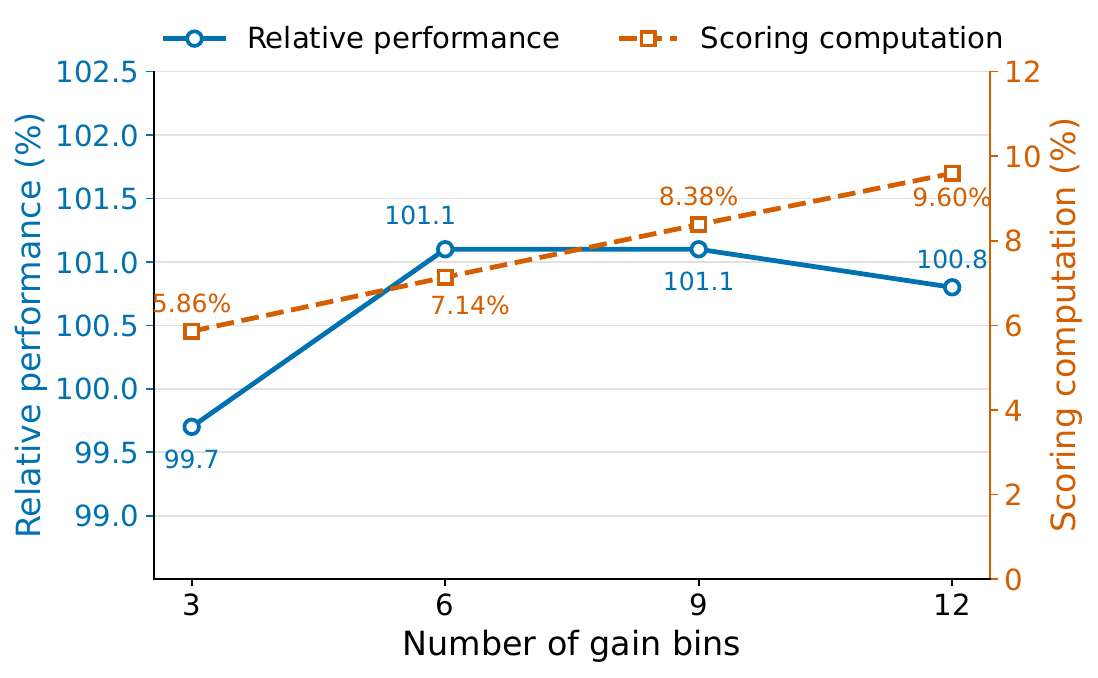}
        \caption{Evidence-region granularity.}
        \label{fig:bin_count_tradeoff}
    \end{subfigure}
    \caption{Hyperparameter sensitivity and scoring cost of DOVAS on
    LLaVA-665K using LLaVA-v1.5-7B. The blue curve reports performance relative
    to full-data training, and the orange curve reports online-selection
    FLOPs as a percentage of online compute,
    $100C_{\mathrm{online\ selection}}/C_{\mathrm{total}}$.}
    \label{fig:computational_cost_ablation}
    \vspace{-1em}
\end{figure*}

\subsubsection{Performance and Computational Cost Trade-off}

We study the accuracy and computational cost trade-off of the main DOVAS hyperparameters using
LLaVA-v1.5-7B on LLaVA-665K. In Figure~\ref{fig:computational_cost_ablation},
the left axis reports performance relative to full-data training, and the right
axis reports online-selection FLOPs as a percentage of online compute,
$100C_{\mathrm{online\ selection}}/C_{\mathrm{total}}$. Parameter training
and online selection count toward the budget, which is capped at 50\% of
the full-data baseline training compute. Offline annotation and preparation
are excluded; the accounting boundary is specified in
Appendix~\ref{app:compute_accounting}.

\paragraph{Refresh interval.}
A shorter refresh interval updates the region probabilities more frequently
and follows changes in the model and optimizer more closely. This improves
sampling decisions, but frequent scoring also incurs additional computation.
We therefore use an interval of 100 optimizer steps, which retains strong
performance at a moderate overhead.

\paragraph{Proxy mini-batch size.}
We vary the number of examples drawn per objective at each allocation refresh
while keeping the fixed proxy pools $\mathcal{P}_a$, $\mathcal{P}_v$, and
$\mathcal{P}_s$ unchanged. Larger proxy mini-batches give more reliable
gradient estimates for the A/V/S utilities. The gain largely saturates at
16 samples per objective per refresh, whereas the online-selection cost
continues to increase. We therefore use $|\mathcal{Q}_x^{(q)}|=16$ for
each active objective in the remaining experiments. The horizontal axis in
Figure~\ref{fig:proxy_sample_tradeoff} denotes this per-refresh mini-batch
size, not the number of samples reserved in a proxy pool.

\paragraph{Number of evidence bins.}
The number of bins controls the granularity of the fixed data partition. Too
few bins merge samples with different evidence levels, while too many bins
fragment the data and make regional estimates less stable. Six bins match the
best observed performance with lower overhead than finer partitions and are
used as the default. Overall, performance remains stable around these choices,
showing that DOVAS is not sensitive to a narrow hyperparameter setting.

%% file: section/conclusion.tex
\section{Conclusion}

Data selected before training need not remain equally useful as a multimodal
model learns. Dynamic selection can respond to these changes, but must
balance the cost of reassessment with the relevance of its scoring objective.
In particular, answer-loss reduction alone does not establish whether an
update improves the use of visual evidence. We introduced DOVAS to guide
selection through both answer and visual counterfactual objectives. It
organizes data into fixed evidence regions within semantic clusters, then
uses the current optimizer state to estimate how regional updates affect
predictions with correct, missing, and incorrect images. Periodic regional
probes allow the sampling distribution to adapt without rescoring every
example or rebuilding the partition. Across the evaluated datasets and
models, DOVAS matches or exceeds full-data performance on average under an
online compute cap equal to half the baseline training compute. These
results suggest that multimodal data value should not be treated as a fixed property of a sample, but should also reflect when and how that sample contributes to the current optimization process.

\paragraph{Acknowledgement. }This work is supported in part by the National Natural Science Foundation of China under grant 62576122, Guangdong Basic and Applied Basic Research Foundation under grant 2026A1515011139, and Shenzhen Science and Technology Program under grant JCYJ20260611101214019.

% \section{AI Use Statement}
% We only use AI to aid or polish writing

%% file: section/appendix.tex
\clearpage
\section{Optimization Interpretation of Regional Allocation}
\label{app:theoretical_analysis}

This section gives an optimization interpretation of the regional utilities
and dynamic allocation used by DOVAS. We analyze the allocation problem at a
single refresh while treating the measured utilities as fixed. The result
characterizes the allocation objective gap under the given utilities; it does
not compare the training trajectories induced by different allocation policies.

\subsection{One-Step Regional Update Utility}

Let $\mathcal{I}=\{0,\ldots,M\}$ be the set of evidence regions. At refresh
$q$, DOVAS draws a probe batch $\mathcal{C}_b^{(q)}$ from each region $b$ and
computes
\begin{equation}
    g_b^{(q)}=
    \nabla_\theta
    \mathcal{L}_{\mathrm{MM}}
    (\theta_q;\mathcal{C}_b^{(q)}).
    \label{eq:app_region_gradient}
\end{equation}
At refresh $q$, the fixed proxy pools supply mini-batches
$\mathcal{Q}_a^{(q)}$, $\mathcal{Q}_v^{(q)}$, and $\mathcal{Q}_s^{(q)}$.
The three stochastic proxy gradients are
\begin{equation}
    g_x^{(q)}=\nabla_\theta\widehat J_x^{(q)}(\theta_q),
    \qquad x\in\{a,v,s\},
    \label{eq:app_proxy_gradients}
\end{equation}
where $\widehat J_x^{(q)}$ is the mini-batch objective defined in
Equation~\ref{eq:sampled_proxy_gradient}. We condition on these sampled
mini-batches when interpreting the measured utilities below.
Rather than assuming that the optimizer is a fixed linear preconditioner,
DOVAS applies its complete update rule to a copy of the current optimizer
state:
\begin{equation}
    (\theta_{q,b}^{+},s_{q,b}^{+})
    =\operatorname{Opt}(\theta_q,s_q,g_b^{(q)}),
    \qquad
    u_b^{(q)}=\theta_q-\theta_{q,b}^{+}.
    \label{eq:app_virtual_update}
\end{equation}
Thus, $u_b^{(q)}$ already includes the current learning rates, parameter-group
scales, optimizer moments, and weight decay. When the optimizer admits a local
linear approximation, the update takes the form
$u_b^{(q)}\approx P_qg_b^{(q)}$, but the analysis below does not require this
approximation.

For any sampled proxy objective $\widehat J^{(q)}$ with a locally Lipschitz
gradient, a first-order expansion around $\theta_q$ gives
\begin{equation}
    \widehat J^{(q)}(\theta_{q,b}^{+})
    =\widehat J^{(q)}(\theta_q)
    -\left\langle u_b^{(q)},\nabla_\theta\widehat J^{(q)}(\theta_q)\right\rangle
    +\mathcal{O}(\|u_b^{(q)}\|^2).
    \label{eq:app_taylor_utility}
\end{equation}
This motivates the three regional utilities
\begin{equation}
    A_b^{(q)}=\left\langle u_b^{(q)},g_a^{(q)}\right\rangle,
    \quad
    V_b^{(q)}=\left\langle u_b^{(q)},g_v^{(q)}\right\rangle,
    \quad
    S_b^{(q)}=\left\langle u_b^{(q)},g_s^{(q)}\right\rangle.
    \label{eq:app_regional_utilities}
\end{equation}
A positive value predicts a local reduction in the corresponding sampled
proxy objective, up to the second-order remainder. Prediction of improvement
over the full proxy pool additionally depends on mini-batch gradient
estimation error. In particular, $A_b^{(q)}$
measures the predicted reduction in real-image answer loss. Since $J_v$ and
$J_s$ are defined as the real-image loss minus the blind and negative-image
losses, respectively, reducing them increases the counterfactual-minus-real
loss gaps. This describes proxy losses rather than guaranteeing improved
visual capability. Appendix~\ref{app:utility_visual_diagnostics} examines the
correct-image and counterfactual terms separately.

\subsection{Entropy-Regularized Region Allocation}

After cross-region standardization and exponential moving-average smoothing,
the combined utility used in the main method is
\begin{equation}
    U_b^{(q)}=
    \widehat A_b^{(q)}+
    \widehat V_b^{(q)}+
    \widehat S_b^{(q)}.
    \label{eq:app_combined_utility}
\end{equation}
Let $K=|\mathcal{I}|=M+1$ and
$\Delta_K=\{\pi\in\mathbb{R}_{+}^{K}:\sum_{b\in\mathcal{I}}\pi_b=1\}$.
For a fixed refresh, the DOVAS allocation is the solution to
\begin{equation}
    \max_{\pi\in\Delta_K}\quad
    F_q(\pi)
    =\sum_{b\in\mathcal{I}}\pi_bU_b^{(q)}
    +\tau H(\pi),
    \qquad
    H(\pi)=-\sum_{b\in\mathcal{I}}\pi_b\log\pi_b.
    \label{eq:app_allocation_problem}
\end{equation}
The first term favors regions with higher combined measured utility for the
proxy objectives. The entropy term controls concentration and is,
up to an additive constant, equivalent to a KL penalty toward the uniform
distribution.

To obtain the solution, introduce a multiplier $\nu$ for probability
normalization. For an interior point, stationarity of
\begin{equation}
    \mathcal{G}(\pi,\nu)
    =\sum_b\pi_bU_b^{(q)}
    -\tau\sum_b\pi_b\log\pi_bu
    +\nu\left(\sum_b\pi_b-1\right)
    \label{eq:app_allocation_lagrangian}
\end{equation}
requires
\begin{equation}
    U_b^{(q)}-\tau(\log\pi_b+1)+\nu=0.
    \label{eq:app_allocation_stationarity}
\end{equation}
Normalizing the resulting exponential weights gives
\begin{equation}
    \boxed{
    \pi_{q,b}^{*}
    =\frac{\exp(U_b^{(q)}/\tau)}
    {\sum_{j\in\mathcal{I}}\exp(U_j^{(q)}/\tau)}
    =\operatorname{softmax}_b\!\left(U^{(q)}/\tau\right).}
    \label{eq:app_optimal_allocation}
\end{equation}
For $\tau>0$, entropy is strictly concave on the simplex, while the utility
term is linear. Hence, $F_q$ is strictly concave and
Equation~\ref{eq:app_optimal_allocation} is its unique global maximizer. The
softmax also assigns positive probability to every region for finite
utilities. Semantic coverage is preserved separately through the cluster
shares $\rho_c$ used within each region.

This formulation matches Equation~\ref{eq:dynamic_region_allocation} in the
main text. In particular, the initial distribution $\pi_0$ is used only for
the first training block and is not a KL prior after the first refresh. The
implemented combined utility also assigns equal weight to the three
standardized components; it does not introduce constraint multipliers or
dual updates.

\subsection{Allocation Suboptimality under Measured Utilities}

The allocation objective characterizes the objective gap when a fixed or
previously optimal distribution is evaluated under the current measured
utilities. Define
\begin{equation}
    Z_q=\sum_{j\in\mathcal{I}}\exp(U_j^{(q)}/\tau),
    \qquad
    \log\pi_{q,b}^{*}=\frac{U_b^{(q)}}{\tau}-\log Z_q.
    \label{eq:app_partition_function}
\end{equation}
For any $\pi\in\Delta_K$,
\begin{align}
    \tau D_{\mathrm{KL}}(\pi\Vert\pi_q^{*})
    &=\tau\sum_b\pi_b
    \log\frac{\pi_b}{\pi_{q,b}^{*}}\nonumber\\
    &=\tau\log Z_q-F_q(\pi).
    \label{eq:app_kl_identity}
\end{align}
Evaluating this identity at $\pi_q^{*}$ gives
$F_q(\pi_q^{*})=\tau\log Z_q$, and therefore
\begin{equation}
    \boxed{
    F_q(\pi_q^{*})-F_q(\pi)
    =\tau D_{\mathrm{KL}}(\pi\Vert\pi_q^{*}).}
    \label{eq:app_allocation_regret}
\end{equation}
If the allocation from the preceding refresh is retained, its current
allocation objective gap is
\begin{equation}
    F_q(\pi_q^{*})-F_q(\pi_{q-1}^{*})
    =\tau D_{\mathrm{KL}}
    (\pi_{q-1}^{*}\Vert\pi_q^{*}).
    \label{eq:app_stale_step_regret}
\end{equation}
The gap is zero when the relative regional utility profile is unchanged and
is strictly positive whenever the old and current optimal allocations differ.
For any fixed allocation $\pi^{\mathrm{static}}$, summing over refreshes gives
\begin{equation}
    \boxed{
    \sum_q\left[
    F_q(\pi_q^{*})-F_q(\pi^{\mathrm{static}})
    \right]
    =\tau\sum_q
    D_{\mathrm{KL}}
    (\pi^{\mathrm{static}}\Vert\pi_q^{*}).}
    \label{eq:app_cumulative_staleness_regret}
\end{equation}
This identity sums objective gaps over a given sequence of measured utilities.
The fixed and adaptive distributions are evaluated against that same sequence;
separately training them would generally produce different model states and
utilities. The result therefore explains the allocation rule at each refresh,
without proving that its training trajectory outperforms a static policy,
converges globally, or improves final benchmark performance.

\section{Implementation Details}
\label{sec:implementation_details}

\paragraph{Training configuration.}
For every dataset--model pair, the Full Data baseline is trained for one epoch
over the complete eligible training pool. Text-only records and the common
held-out proxy samples are removed before training, and the resulting
multimodal pool is shared by Full Data and all selection methods. We train
the language model and multimodal connector in BF16 using AdamW, keep the
visual encoder frozen, and clip the gradient norm to 1.0.
Table~\ref{tab:training_hyperparameters} summarizes the
model-specific configurations. The effective batch size denotes the global
number of examples after gradient accumulation. Each learning-rate schedule
uses linear warm-up over the first 3\% of parameter-training updates, followed
by cosine decay to one half of the peak learning rate. The scheduler advances
only after a parameter update; proxy and regional-probe computations do not
advance it. For budgeted methods, the schedule is rescaled to the number of
parameter updates allowed by the remaining online compute budget.
Random sampling, static selection, and the OPUS protocol are specified in
Appendix~\ref{app:baseline_protocol}.

\begin{table}[t]
    \centering
    \caption{Target-model training configurations. Full Data is trained for
    one epoch; all methods within a model block use the same optimizer,
    effective batch size, and learning-rate schedule.}
    \label{tab:training_hyperparameters}
    \setlength{\tabcolsep}{4.0pt}
    \renewcommand{\arraystretch}{1.08}
    \begin{tabular}{lcccc}
        \toprule
        Target model & Optimizer & Peak LR & Effective batch & Schedule \\
        \midrule
        LLaVA-v1.5-7B
        & AdamW & $1\times10^{-5}$ & 16
        & 3\% warm-up + cosine to $5\times10^{-6}$ \\
        Qwen2.5-VL-7B
        & AdamW & $1\times10^{-5}$ & 16
        & 3\% warm-up + cosine to $5\times10^{-6}$ \\
        Qwen3.5-4B
        & AdamW & $1\times10^{-5}$ & 16
        & 3\% warm-up + cosine to $5\times10^{-6}$ \\
        \bottomrule
    \end{tabular}
\end{table}

\paragraph{Dynamic-allocation configuration.}
We construct five equal-frequency positive-evidence regions and one additional
region for samples that do not satisfy the real-image condition, giving six
regions in total. DOVAS refreshes the allocation every $R=100$
optimizer steps. At each refresh, we draw a semantically stratified probe
batch of eight examples from every region, corresponding to 48 regional probe
examples in total. For each active objective $x\in\{a,v,s\}$, we draw a
fresh mini-batch $\mathcal{Q}_x^{(q)}$ of 16 examples from its fixed proxy
pool $\mathcal{P}_x$ and compute the stochastic gradient in
Equation~\ref{eq:sampled_proxy_gradient}. These mini-batches are shared across
the regional utility evaluations within a refresh; they are drawn again at
the next refresh, while pool membership remains fixed.

We set the initial-distribution temperature $\tau_0$ and the dynamic
allocation temperature $\tau$ to 1.0. The standardized regional utilities are
smoothed with an EMA factor of $\beta=0.9$. All three objectives have equal
weights. The value of $\tau$ is fixed using a pre-training allocation-stability
criterion without consulting downstream evaluation results.

\paragraph{Semantic clustering and proxy construction.}
We remove the image placeholder from the first user instruction and encode the
remaining text using Qwen3.5-4B. The embeddings are partitioned into 20 semantic clusters using MiniBatchKMeans. Evidence scores and region boundaries are computed within
each semantic cluster to avoid directly comparing samples from unrelated task
types.

We reserve 1.5\% of every semantic-cluster--region cell as a common held-out
proxy pool. Proxy quotas are proportional to the original sizes of these
cells. The answer proxy pool $\mathcal{P}_a$ retains samples with the largest
answer-compatibility scores $q_i^a$. The visual proxy pool $\mathcal{P}_v$ retains
samples with positive real-versus-blind gain and large $q_i^v$. The
specificity proxy pool $\mathcal{P}_s$ contains at most 5,000 independently selected
targets with verified negative images. For each target, we retrieve
semantically similar candidates from the same instruction cluster while
excluding the original image and candidates with identical or strongly
overlapping answers. A pair is retained only if swapping the two images
increases the corresponding response loss in both directions by more than
0.01. Target examples and negative images are unique within
$\mathcal{P}_s$. All proxy samples are excluded from parameter training for
every compared method. These rules determine the fixed pool membership and
sizes; the 16-example setting controls only the mini-batch drawn from each
active objective pool at each refresh.

\section{Baseline Protocol under the Online Compute Budget}
\label{app:baseline_protocol}

This section details the baseline configurations used in
Tables~\ref{tab:main_results_llava665k} and
\ref{tab:main_results_visionflan186k}. Random sampling, static selection,
and the multimodal adaptation of OPUS use the same online compute cap.
The 50\% setting specifies computation relative to full-data training,
rather than a common fraction of retained examples.

\subsection{Common Training Conditions and Accounting Boundary}
\label{app:baseline_common_conditions}

Let $\mathcal{D}_{\mathrm{tr}}$ denote the eligible multimodal instruction
pool after removing text-only records and the common held-out examples.
The exclusions belong to the shared dataset manifest. All methods for a dataset--model
pair use the same starting checkpoint, image preprocessing, conversation
template, sequence-length limit, trainable parameters, AdamW configuration,
and global update batch size of 16. The visual encoder is frozen, and the
language model and multimodal connector are trained, following
Appendix~\ref{sec:implementation_details}. The computation budget constraint is also aften adapted in the field of dataset distillation \citep{zhong2025hierarchical,zhong2025going,li2025dd,gu2025temporal,zhong2026rectified,zhong2026towards}.

Full Data makes one pass over $\mathcal{D}_{\mathrm{tr}}$, defining
$C_{\mathrm{full}}$. Each budgeted run obeys
\begin{equation}
    C_{\mathrm{training}}+C_{\mathrm{online\ selection}}
    \leq \alpha C_{\mathrm{full}},
    \qquad \alpha=0.5
    \quad\text{in the reference configuration}.
    \label{eq:baseline_online_cap}
\end{equation}
The accounting boundary is the same as in
Appendix~\ref{app:compute_accounting}. Selection cost includes candidate and
proxy forward/backward passes, preconditioning, gradient projections, and
selection arithmetic, including work on rejected candidates. Offline
preparation is accounted for separately. All baseline scores in the
comparison are obtained under this common training protocol.

\subsection{Random Sampling and Static Selection}
\label{app:static_subset_protocol}

Random in the main tables samples training examples at random from the
common eligible pool $\mathcal{D}_{\mathrm{tr}}$, without replacement.
It traverses a random ordering of this pool until the next update would
exceed the online compute cap. It uses the same training configuration as
the other budgeted methods.

Static methods follow the scoring, clustering, and diversity rules of their
respective baseline implementations. We expand the candidate set under these
rules to supply enough distinct examples for one training pass within
$0.5C_{\mathrm{full}}$. The selected pool is fixed before parameter training,
and its examples are used without replacement. Budget matching therefore
uses a larger candidate set rather than repeated epochs over a small subset.
The retained fraction is determined by the cost of this single pass, with
any online-selection cost charged to the same cap; it is not selected using
downstream test scores. Retained sample counts depend on input lengths and
selection costs. Training stops at the last
complete update allowed by the cap, or when eligible examples are exhausted.

With the global batch size of 16, a run completing $K_m$ full parameter
updates visits $16K_m$ distinct training examples under this sampling
protocol. Its realized coverage is $16K_m/|\mathcal{D}_{\mathrm{tr}}|$.
A 50\% compute cap does not imply that exactly half of the examples are visited. These
single-pass rules apply to Random and the static subset baselines.

DOVAS-Static instead fixes the initialized sampling mixture over the eligible
pool, using the same evidence regions as DOVAS. DOVAS updates this mixture
during training. Both use the same online cap. For all budgeted methods,
executed FLOPs determine stopping as specified in
Appendix~\ref{app:compute_accounting}; the learning-rate schedule advances
only with parameter updates, following
Appendix~\ref{sec:implementation_details}.

\subsection{VisNec and VIG Selection Rules}
\label{app:retention_vig_protocol}

For offline visual scoring, VisNec and VIG use the same Qwen3.5-9B checkpoint
as DOVAS. The comparison therefore holds the scoring model fixed while
retaining each method's selection criterion. This shared offline scorer is
separate from the target model used for training and online proxy gradients.

VisNec computes its two-condition scores with this shared scorer
and uses 20 instruction clusters \citep{dong2026visnec}. Only examples with
positive visual-necessity scores are eligible for selection. These rules
define its selection criterion, while the common online budget controls
training computation.

VIG preserves token selection \citep{lee2026selective}: the full answer is supplied as context, but
only answer tokens meeting the sample-selection threshold contribute to the
loss. Its visual-absence condition uses Gaussian blur, and its scores are
computed with the shared Qwen3.5-9B scorer. Masking answer-token losses does not remove their
contextual computation or automatically reduce transformer FLOPs; accounting
follows the operations actually executed.

\subsection{OPUS Inputs, Proxy Objective, and Candidate Selection}
\label{app:opus_mm_protocol}

OPUS adapts the selection algorithm of \citet{wang2026opus} to visual
instruction tuning. Each candidate is a complete $(v_i,x_i,y_i)$ example.
Scoring uses per-example mean answer-token negative log-likelihood conditioned
on the real image and instruction. It uses at most the first 512 answer
tokens while retaining the complete image-token block and the instruction
under the common preprocessing limit. Selected examples receive the ordinary
training loss over all answer tokens allowed by the common sequence limit.
Candidate and proxy gradients propagate through the multimodal connector
and language model; masking image and instruction labels does not detach
their activations.

The proxy pool is DOVAS's fixed answer pool $\mathcal{P}_a$, with real-image
answer loss as its objective. This shared, training-derived pool replaces
the benchmark-retrieved Bench-Proxy of the original pipeline. OPUS thus
specifies a common-proxy multimodal selector, rather than the original
benchmark-informed OPUS pipeline.

A single uniformly sampled training update initializes the AdamW moments
and is charged to the budget. At each subsequent parameter update, the
selector draws 32 distinct candidates from a reshuffled training stream and
a fresh 16-example proxy batch, then selects 16 candidates without
replacement. Rejected candidates are consumed from the stream and become
eligible again at its next reshuffle. Selection uses the current AdamW state,
the frozen-preconditioner approximation, and OPUS's sequential
proxy-alignment score with its accumulated within-batch redundancy penalty.
The proxy direction is unpreconditioned. The effective candidate displacement
includes the learning rate exactly once.

Selection-only statistics are discarded before the ordinary clipped training
update and do not alter the stored optimizer state. OPUS uses no evidence
regions, regional EMA, or visual counterfactual objectives. It is therefore
operationally distinct from DOVAS's answer-only regional ablation. Candidate
selection and the resulting training update are both subject to the remaining
online budget.

\subsection{Projection, Score Calibration, and Reproducibility}
\label{app:opus_projection_records}

OPUS uses fixed, layer-specific CountSketch maps of dimension 8192 with
projection seed 42. Candidate and proxy sketches within a layer share the
same map. Linear-layer gradients are accumulated over token positions before
projection; an entire sequence is not treated as a single rank-one gradient.
Matrix contributions are processed in layer/chunk order using activation
and backpropagation factors. Other trainable parameter types contribute
their directly computed per-example gradients, and tied parameters are
counted once. Inner products and score statistics accumulate in FP32.
Projection and preconditioning are charged to online selection.

At each sequential draw, the current redundancy-adjusted scores over the
remaining candidates are standardized by their mean and standard deviation,
with a $10^{-12}$ denominator floor. Boltzmann sampling uses temperature
0.9; zero-variance scores yield uniform sampling. This score calibration is
an explicit OPUS adaptation for variable-length multimodal losses.

The machine-readable record format includes exact checkpoint and
scorer identifiers, code revision, trainable parameter names, training and
proxy manifests, selected-pool sizes, random seeds,
update count, distinct examples visited, effective passes, processed and
supervised token counts, and realized training and selection FLOPs. Runtime,
peak memory, offline preparation, and configuration-search costs are separate
fields.

\section{Training and Online Selection Compute}
\label{app:compute_accounting}

We measure the online computation of one instruction-tuning run as
\begin{equation}
    C_{\mathrm{total}}
    = C_{\mathrm{training}}
    + C_{\mathrm{online\ selection}}.
    \label{eq:total_compute}
\end{equation}
Here $C_{\mathrm{total}}$ denotes the total within this online accounting
boundary. Both terms use the same floating-point operation (FLOP) convention,
with costs determined by the target model, input shapes, and operations
executed. Token counts alone do not account for differences in visual
processing or forward and backward computation.

\paragraph{Offline annotation and preparation.}
Offline annotation and preparation are outside the reported compute budget
for all methods. For DOVAS, these operations include instruction encoding
and clustering, Qwen3.5-9B scoring under the real, blind, and negative-image
conditions, negative-image retrieval and verification, and construction of
the evidence regions and proxy pools. The prepared regions, annotations,
and proxy pools are inputs to the online training run. Method-specific
offline scoring and selector preparation for baselines follow the same
exclusion.

\paragraph{Training computation.}
$C_{\mathrm{training}}$ includes the forward and backward computation and
optimizer updates used to train the target model. It includes forward passes
through the frozen visual encoder and activation recomputation during
backpropagation. Probe and proxy
evaluations used only to guide selection belong to the online-selection term.

\paragraph{Online-selection computation.}
$C_{\mathrm{online\ selection}}$ includes all allocation refreshes: stochastic
proxy-gradient evaluation on the sampled mini-batches
$\mathcal{Q}_x^{(q)}$ under the required real, blind, and negative conditions;
regional probe gradients; virtual optimizer-update arithmetic; utility
evaluation; and normalization, smoothing, and probability updates. Shared
computations within a refresh are counted once. State copying and memory
traffic affect runtime but do not themselves contribute FLOPs.

\paragraph{Budget normalization and stopping.}
Let $C_{\mathrm{full}}$ denote the parameter-training compute of the
corresponding full-data baseline on the same dataset and target model.
A budget ratio $\alpha$ specifies the online compute cap
\begin{equation}
    B = \alpha C_{\mathrm{full}},
    \qquad C_{\mathrm{total}} \leq B.
    \label{eq:compute_budget}
\end{equation}
The default 50\% budget uses $\alpha=0.5$ and includes both terms in
Equation~\ref{eq:total_compute}. Every method's online selection is charged
against its cap; offline annotation and preparation are excluded.
Training starts from the pretrained checkpoints; their original
pretraining and downstream benchmark evaluation are also outside this
boundary for all methods.

After offline preparation, the online compute counter starts at zero.
The budget covers at least one parameter-training update.
Before executing an update or an allocation refresh, its FLOP cost is
determined for the scheduled inputs and checked against the remaining
budget. The run stops before the next scheduled operation exceeds $B$,
leaving any insufficient residual budget unused.
Algorithm~\ref{alg:dovas} denotes these operation costs by
$c_{\mathrm{train}}$ and $c_{\mathrm{selection}}$, respectively.

The online-selection overhead is
$100C_{\mathrm{online\ selection}}/C_{\mathrm{total}}$ percent. Under a fixed
online budget, increasing selection computation reduces the computation
available for parameter training. Comparisons across offline scorer sizes
use the same online cap; offline scoring is not deducted from it.

\subsection{Compute Breakdown at the 50\% Cap}
\label{app:compute_breakdown_50}

Table~\ref{tab:compute_breakdown_50} gives an equal-cost reference estimate for
LLaVA-v1.5-7B on LLaVA-665K under the default allocation settings.
With an effective training batch size of 16, each interval of 100 optimizer
steps processes 1,600 training examples, counting repeated visits.
One allocation refresh evaluates $6\times8=48$ regional probe examples
under the real-image condition, 16 answer-objective conditions,
$2\times16=32$ visual-objective conditions, and $2\times16=32$
specificity-objective conditions. The total is therefore
$48+16+32+32=128$ sample--condition evaluations. The A/V/S gradients
are shared across regions, so their condition counts are not multiplied by
the number of regions.

Charging every sample--condition evaluation as a full real-image evaluation
gives an online-selection share of
\begin{equation}
    h_{\mathrm{ref}}
    =\frac{128}{1{,}600+128}\approx7.41\%.
    \label{eq:selection_reference_share}
\end{equation}
We use this as a conservative upper reference for the sample--condition
evaluation cost under this approximation. In the blind condition, image
placeholders are replaced and the expanded visual-token block is omitted,
so those evaluations cost less than full real-image evaluations. This
reduces the evaluation cost relative to the reference calculation. The
7.41\% value is neither a measured run-level share nor an unconditional
bound on all selection FLOPs: virtual updates and other selection arithmetic
also contribute. We count these operations in
$C_{\mathrm{online\ selection}}$ using the FLOP convention defined above.

\begin{table}[t]
    \centering
    \caption{\textbf{Reference compute breakdown at the 50\% online budget.}
    LLaVA-v1.5-7B on LLaVA-665K with the default allocation settings.
    Values use the full-image, equal-cost approximation in
    Equation~\ref{eq:selection_reference_share}, rather than measured
    run-level FLOPs. The selection share is a conservative reference for
    sample--condition evaluations.}
    \label{tab:compute_breakdown_50}
    \setlength{\tabcolsep}{6pt}
    \renewcommand{\arraystretch}{1.15}
    \begin{tabular}{lcc}
        \toprule
        Component & \shortstack{Reference share of DOVAS\\online compute (\%)}
                  & \shortstack{Reference share of Full Data\\training compute (\%)} \\
        \midrule
        Parameter training & 92.59 & 46.30 \\
        Online selection & 7.41 & 3.70 \\
        \midrule
        Total within budget & 100.00 & 50.00 \\
        Offline annotation/preparation & Excluded & Excluded \\
        \bottomrule
    \end{tabular}
\end{table}

For a run with selection share
$h=C_{\mathrm{online\ selection}}/C_{\mathrm{total}}$, let
$f=C_{\mathrm{total}}/C_{\mathrm{full}}\leq0.5$.
Its training and selection costs relative to the full-data reference are
$f(1-h)$ and $fh$, respectively.

\section{Algorithm Overview}
\label{app:algorithm_overview}

Algorithm~\ref{alg:dovas} summarizes the complete DOVAS pipeline. The offline
stage constructs fixed evidence regions and proxy pools, while the online stage
updates only the regional sampling distribution. All virtual optimizer steps
are evaluated on copies of the current state and are discarded after the
regional utilities are measured. The accumulated online compute includes
parameter training and online selection as defined in
Appendix~\ref{app:compute_accounting}.

\begin{algorithm}[t]
    \caption{Dynamic Optimization-Aligned Data Selection (DOVAS)}
    \label{alg:dovas}
    \begin{algorithmic}[1]
        \Require Training pool $\mathcal{D}$; fixed scorer $O$; target model
        $\theta$ and optimizer state $s$; number of positive-evidence bins $M$;
        refresh interval $R$; proxy mini-batch size $m$ (default 16);
        temperatures $\tau_0,\tau$; EMA factor $\beta$;
        feasible online compute budget $B$
        \Ensure Fine-tuned parameters $\theta$
        \Statex \textbf{Offline initialization}
        \State Cluster instructions by semantic intent and assign each sample
        a cluster index $c_i$
        \State Compute real-image and blind losses; retrieve and verify
        negative images within each cluster to obtain negative-image losses
        \State Compute within-cluster scores $q_i^a,q_i^v,q_i^s$ using
        Equation~\ref{eq:offline_percentiles}
        \State Compute the real-image condition $\chi_i$ and evidence score
        $r_i=\chi_iq_i^aq_i^vq_i^s$
        \State Construct fixed regions $\{\mathcal{D}_b\}_{b=0}^{M}$ using
        Equation~\ref{eq:evidence_regions}
        \State Set $\pi^{(0)}\gets
        \operatorname{softmax}(\bar{\mathbf r}/\tau_0)$ and record cluster
        shares $\rho_c$
        \State Build held-out proxy pools $\mathcal{P}_a,\mathcal{P}_v,
        \mathcal{P}_s$ and exclude them from parameter-training regions
        \Statex \textbf{Dynamic training}
        \State $q\gets0$ and $C_{\mathrm{total}}\gets0$
        \While{$C_{\mathrm{total}}<B$}
            \For{$k=1$ to $R$}
                \State Draw region $b\sim\pi^{(q)}$ and form a batch
                $\mathcal{B}$ from $\mathcal{D}_b$ according to $\rho_c$
                \State Determine the training-update cost $c_{\mathrm{train}}$
                for $\mathcal{B}$
                \If{$C_{\mathrm{total}}+c_{\mathrm{train}}>B$}
                    \State \Return $\theta$
                \EndIf
                \State Update $(\theta,s)$ with the standard instruction-tuning
                loss in Equation~\ref{eq:optimizer_update}
                \State $C_{\mathrm{total}}\gets
                C_{\mathrm{total}}+c_{\mathrm{train}}$
            \EndFor
            \State Draw proxy mini-batches $\mathcal{Q}_x^{(q+1)}\subset\mathcal{P}_x$
            of size $m$ for each active objective $x$
            \State Draw stratified probes $\{\mathcal{C}_b^{(q+1)}\}_{b=0}^{M}$
            and determine the full refresh cost $c_{\mathrm{selection}}$
            \If{$C_{\mathrm{total}}+c_{\mathrm{selection}}>B$}
                \State \Return $\theta$
            \EndIf
            \State $q\gets q+1$; compute stochastic proxy gradients
            $g_x^{(q)}$ on $\mathcal{Q}_x^{(q)}$ using
            Equation~\ref{eq:sampled_proxy_gradient}
            \ForAll{$b\in\{0,\ldots,M\}$}
                \State Compute $g_b^{(q)}$ from the stratified probe
                $\mathcal{C}_b^{(q)}$
                \State Apply one virtual optimizer step on a copy of
                $(\theta,s)$ to obtain $u_b^{(q)}$
                \State Compute $A_b^{(q)},V_b^{(q)},S_b^{(q)}$ using
                Equation~\ref{eq:regional_utilities}
            \EndFor
            \State Standardize the three utilities across regions and update
            their EMA values $\widehat A^{(q)},\widehat V^{(q)},\widehat S^{(q)}$
            \State $U_b^{(q)}\gets\widehat A_b^{(q)}+
            \widehat V_b^{(q)}+\widehat S_b^{(q)}$ for every region $b$
            \State $\pi^{(q)}\gets
            \operatorname{softmax}(U^{(q)}/\tau)$
            \State $C_{\mathrm{total}}\gets
            C_{\mathrm{total}}+c_{\mathrm{selection}}$
        \EndWhile
        \State \Return $\theta$
    \end{algorithmic}
\end{algorithm}

\section{Additional Experimental Results}
\label{app:additional_results}

\subsection{Performance under Different Compute Budgets}

Table~\ref{tab:budget_scaling} compares DOVAS with random sampling on
LLaVA-665K at the reported online compute budgets. DOVAS achieves higher
aggregate performance at each evaluated budget. At the lowest reported
budget, however, the aggregate advantage is modest and the task-level
comparison is mixed: DOVAS improves some benchmarks, ties another, and
underperforms on others. At the higher budgets, its advantage extends across
most benchmarks. The evidence therefore supports an aggregate benefit across
the evaluated budgets, with more consistent task-level gains when more
online computation is available.

Aggregate performance increases with budget for both methods. DOVAS improves
most when moving from the lowest to the intermediate budget, with a smaller
additional gain at the highest budget. Its advantage over random sampling
widens at the intermediate budget and narrows at the highest budget while
remaining positive. DOVAS exceeds the full-data baseline at the higher
reported budgets, but remains below it at the lowest budget. These trends
are limited to the budget settings shown in the table.

\begin{table*}[t]
    \centering
    \caption{Performance of DOVAS under different online compute budgets on LLaVA-665K
    using LLaVA-v1.5-7B, with random sampling evaluated at the same budgets.
    The online compute budget is measured relative to that used for full-data
    training. Rel. is the mean
    benchmark-wise performance normalized by the Full Data result in
    Table~\ref{tab:main_results_llava665k}. The best result in each column within a budget
    is shown in bold, including ties. DOVAS rows are shaded.}
    \label{tab:budget_scaling}
    \setlength{\tabcolsep}{3.2pt}
    \renewcommand{\arraystretch}{1.08}
    \resizebox{\textwidth}{!}{%
    \begin{tabular}{ll*{11}{c}}
        \toprule
        Compute Budget & Method & VQAv2 & GQA & LLaVA-W & SQA-I & TextVQA & MME-P &
        MMB-EN & MMB-CN & POPE & MM-Vet & Rel. \\
        \midrule
        \multirow{2}{*}{30\%}
        & Random & \textbf{74.1} & \textbf{56.2} & \textbf{60.8} & 64.2 & 52.4 & \textbf{1434.2} & 60.6 & \textbf{52.8} & 83.8 & 29.6 & 93.7\% \\
        & \cellcolor{gray!15}\textbf{DOVAS} & \cellcolor{gray!15}73.2 & \cellcolor{gray!15}55.4 & \cellcolor{gray!15}59.0 & \cellcolor{gray!15}\textbf{66.9} & \cellcolor{gray!15}\textbf{54.6} & \cellcolor{gray!15}1402.6 & \cellcolor{gray!15}\textbf{60.7} & \cellcolor{gray!15}\textbf{52.8} & \cellcolor{gray!15}\textbf{84.6} & \cellcolor{gray!15}\textbf{31.0} & \cellcolor{gray!15}\textbf{94.3\%} \\
        \midrule
        \multirow{2}{*}{50\%}
        & Random & 74.5 & 56.3 & 58.8 & \textbf{67.8} & 56.2 & 1423.2 & 62.3 & 54.1 & 85.4 & \textbf{31.7} & 95.9\% \\
        & \cellcolor{gray!15}\textbf{DOVAS} & \cellcolor{gray!15}\textbf{78.9} & \cellcolor{gray!15}\textbf{63.0} & \cellcolor{gray!15}\textbf{69.2} & \cellcolor{gray!15}65.8 & \cellcolor{gray!15}\textbf{59.4} & \cellcolor{gray!15}\textbf{1511.1} & \cellcolor{gray!15}\textbf{65.2} & \cellcolor{gray!15}\textbf{59.3} & \cellcolor{gray!15}\textbf{86.7} & \cellcolor{gray!15}30.7 & \cellcolor{gray!15}\textbf{101.1\%} \\
        \midrule
        \multirow{2}{*}{70\%}
        & Random & 76.3 & 59.8 & 63.2 & \textbf{68.1} & 57.2 & 1472.5 & 63.1 & 56.3 & 86.1 & 29.1 & 97.6\% \\
        & \cellcolor{gray!15}\textbf{DOVAS} & \cellcolor{gray!15}\textbf{79.2} & \cellcolor{gray!15}\textbf{63.2} & \cellcolor{gray!15}\textbf{69.4} & \cellcolor{gray!15}66.9 & \cellcolor{gray!15}\textbf{59.1} & \cellcolor{gray!15}\textbf{1519.8} & \cellcolor{gray!15}\textbf{65.8} & \cellcolor{gray!15}\textbf{59.7} & \cellcolor{gray!15}\textbf{87.1} & \cellcolor{gray!15}\textbf{31.8} & \cellcolor{gray!15}\textbf{102.0\%} \\
        \bottomrule
    \end{tabular}%
    }
\end{table*}

\subsection{Effect of Region Construction and Scorer Scale}
\label{app:region_construction}

Table~\ref{tab:region_construction_ablation} separates two questions: whether
evidence-based region construction helps online allocation, and how the
offline scorer affects the resulting performance. Both comparisons use
LLaVA-v1.5-7B on LLaVA-665K under the same online compute cap of
$0.5C_{\mathrm{full}}$.

We replace the default evidence partition with either randomly assigned
regions or regions defined only by instruction semantics. These two controls
retain the same A/V/S proxy pools and online allocation mechanism as default
DOVAS; only the region construction changes. Random partitioning here refers
to assigning samples to regions, whereas Random in
Table~\ref{tab:main_results_llava665k} refers to randomly selecting training
data.

Both random and semantic-only partitions underperform the evidence-based
partitions across the benchmarks. Even the evidence partition constructed
with the smallest scorer exceeds both alternative partitions in aggregate.
These results support organizing regions by visual evidence for the online
allocator. In particular,
semantic grouping alone does not recover the performance of the proposed
partition, which distinguishes evidence levels within semantic clusters.
This region-construction comparison complements the visual-objective
ablation in Table~\ref{tab:visual_metric_components}: the former examines
how samples are grouped for allocation, while the latter examines which
proxy objectives guide the allocation.

The lower block varies the Qwen3.5 scorer used for the offline evidence scores,
region boundaries, and proxy pools while retaining the target model, training
pool, online compute cap, and allocation hyperparameters. Offline scoring
cost is excluded for every scorer; parameter training and online selection
share the same cap. This comparison evaluates how offline scoring quality
affects the subsequent allocation and training under a fixed online budget.
Performance improves across the tested scorer sizes, with diminishing gains
in aggregate. Qwen3.5-9B achieves the strongest results among the tested
scorers and is used as the default offline scorer; the smaller models serve
as scale-ablation controls.

\begin{table*}[t]
    \centering
    \caption{\textbf{Evidence-based region construction improves dynamic
    allocation.} Results on LLaVA-665K using LLaVA-v1.5-7B at an online compute
    cap of $0.5C_{\mathrm{full}}$. The upper block replaces the default
    evidence partition with random or semantic-only regions while keeping
    the same A/V/S proxy pools and online allocation. The lower block uses
    evidence regions with different Qwen3.5 scorers; shading identifies the
    default scorer, Qwen3.5-9B. Rel. is the mean benchmark-wise performance
    normalized by the Full Data result in
    Table~\ref{tab:main_results_llava665k}. The best result in each column is
    shown in bold.}
    \label{tab:region_construction_ablation}
    \setlength{\tabcolsep}{3.2pt}
    \renewcommand{\arraystretch}{1.08}
    \resizebox{\textwidth}{!}{%
    \begin{tabular}{l*{11}{c}}
        \toprule
        \shortstack[l]{Region construction\\or scorer} & VQAv2 & GQA & LLaVA-W & SQA-I & TextVQA & MME-P &
        MMB-EN & MMB-CN & POPE & MM-Vet & Rel. \\
        \midrule
        \multicolumn{12}{c}{\textit{Alternative region partitions}} \\
        Random partition & 74.0 & 56.8 & 61.7 & 61.8 & 53.5 & 1398.6 & 58.8 & 52.5 & 81.5 & 26.1 & 91.8\% \\
        Semantic-only partition & 74.5 & 56.2 & 61.5 & 61.2 & 54.0 & 1411.0 & 59.2 & 53.6 & 82.2 & 27.7 & 92.6\% \\
        \midrule
        \multicolumn{12}{c}{\textit{Evidence-based partitions: Qwen3.5 scorer scale}} \\
        Qwen3.5-0.8B & 76.2 & 59.8 & 64.7 & 62.8 & 55.5 & 1448.6 & 59.8 & 55.5 & 83.5 & 29.1 & 95.7\% \\
        Qwen3.5-2B & 77.5 & 60.8 & 66.5 & 64.2 & 57.0 & 1477.2 & 62.8 & 56.9 & 85.1 & 29.4 & 97.9\% \\
        Qwen3.5-4B & 78.2 & 62.0 & 67.8 & 65.4 & 58.5 & 1493.1 & 64.0 & 58.3 & 86.1 & 30.1 & 99.7\% \\
        \rowcolor{gray!15}
        Qwen3.5-9B & \textbf{78.9} & \textbf{63.0} & \textbf{69.2} & \textbf{65.8} & \textbf{59.4} & \textbf{1511.1} & \textbf{65.2} & \textbf{59.3} & \textbf{86.7} & \textbf{30.7} & \textbf{101.1\%} \\
        \bottomrule
    \end{tabular}%
    }
\end{table*}

\subsection{Independent Visual Diagnostics and Visual-Objective Ablation}
\label{app:utility_visual_diagnostics}
\begin{figure*}[t]
    \centering
    \begin{subfigure}[t]{0.45\textwidth}
        \centering
        \includegraphics[width=\linewidth]{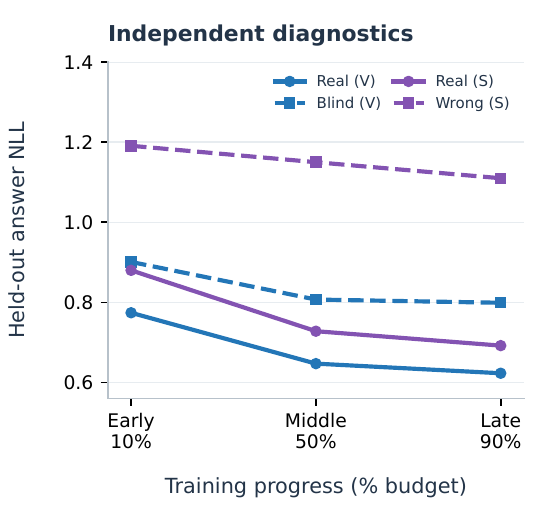}
        \caption{Independent visual diagnostics.}
        \label{fig:independent_visual_losses}
    \end{subfigure}\hspace{0.04\textwidth}%
    \begin{subfigure}[t]{0.45\textwidth}
        \centering
        \includegraphics[width=\linewidth]{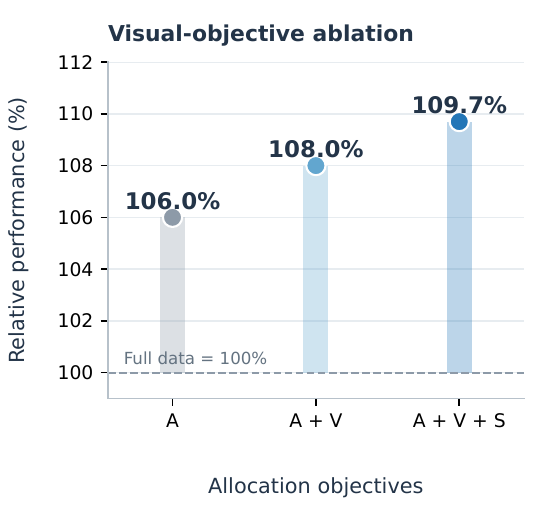}
        \caption{Visual-objective ablation.}
        \label{fig:visual_objective_ablation_plot}
    \end{subfigure}
    \caption{\textbf{Independent visual diagnostics and visual-objective ablation.}
    (a) Independent diagnostic answer NLL under correct-image and
    counterfactual conditions. Colors distinguish V/S diagnostic groups;
    solid and dashed curves denote correct and counterfactual inputs.
    (b) Reported A/V/S ablation on Vision-Flan-186K with LLaVA-v1.5-7B,
    normalized to the corresponding full-data baseline.}
    \label{fig:utility_visual_diagnostics}
\end{figure*}

Figure~\ref{fig:utility_visual_diagnostics} connects independent visual
diagnostics and the benchmark ablation. These measurements address two
complementary questions: whether larger visual loss gaps accompany better
correct-image performance, and whether visual objectives improve downstream
allocation.
Figure~\ref{fig:independent_visual_losses} reports answer NLL on diagnostic
data independent of the samples used for proxy gradients. We show the V and
S diagnostic groups separately, pairing correct images with no images for V
and with matched incorrect images for S. From early to late training, loss
decreases under all three input conditions, with a larger reduction for
correct images in both groups. Larger counterfactual-minus-correct-image
gaps therefore accompany better correct-image answer loss on these independent
sets. This supports the intended behavior of the allocation proxies; it does
not by itself establish higher diagnostic accuracy or improved visual grounding.
Figure~\ref{fig:visual_objective_ablation_plot} reproduces the Vision-Flan-186K
results from Table~\ref{tab:visual_metric_components}. Adding V to A and then
S to A+V improves aggregate benchmark performance with the evidence regions
and optimizer-aligned allocation mechanism held fixed. These are conditional
component comparisons; they do not isolate S alone or establish V/S synergy.
Together, the diagnostics and ablation support the benefit of counterfactual
objectives within this framework. The
benchmark panel visualizes the existing ablation, rather than an additional
experiment or diagnostic-set accuracy measurement. The panels report point
estimates without uncertainty intervals.

\subsection{Average Mixture versus State-Dependent Allocation}
\label{app:average_mixture}

Table~\ref{tab:average_mixture_ablation} compares initialized and
retrospectively averaged fixed mixtures with state-dependent allocation.
DOVAS-Static holds the initialized distribution $\pi_0$ fixed.
The \emph{Average-mixture static} control instead uses the realized regional
training shares from a completed DOVAS run. If $b_k$ is the region used for
training update $k$ in that run, define
\begin{equation}
    n_b=\sum_{k=1}^{K}\mathbf{1}\{b_k=b\},
    \qquad
    \bar\pi_b=\frac{n_b}{\sum_{j=0}^{M}n_j}.
    \label{eq:average_mixture_static}
\end{equation}
Here $K$ counts completed parameter updates, including the initial training
block; selection probes are excluded and repeated visits are counted.
Because Algorithm~\ref{alg:dovas} draws one region per training update,
$\bar\pi$ measures the realized share of regional updates, rather than an
unweighted average of the probabilities at refreshes or a token/FLOP share.

The control restarts from the same model initialization and initial optimizer
state, samples regions from the fixed $\bar\pi$ throughout training, and
retains the same evidence partition, within-region sampling, batch formation,
training optimizer, and learning-rate schedule. It does not replay the
original region sequence. This preserves the source run's aggregate regional
shares in expectation while removing their dependence on the current state.
DOVAS uses the state-dependent distribution $\pi^{(q)}$.

Average-mixture static is a retrospective control: $\bar\pi$ is constructed
from a completed dynamic run on the same dataset and target model.
Its retraining run uses the default online compute cap defined in
Appendix~\ref{app:compute_accounting}. The prior dynamic run supplies the
retrospective mixture and is separate from the evaluated retraining run;
its cost is outside the retraining cap, as is offline annotation. This
control therefore has access to prior-run information.
The fixed mixture avoids dynamic refresh costs during retraining, leaving
more of the retraining budget for parameter updates.
This is a comparison of allocation policies under that cap, with prior-run
information available to the average-mixture control.

On both datasets, Average-mixture static outperforms the initialized fixed
mixture in aggregate, while DOVAS achieves the strongest overall performance.
Thus, the source run's aggregate allocation provides a useful fixed mixture,
but does not recover the benefit of adapting allocation to the current state.
DOVAS improves over Average-mixture static across the LLaVA benchmarks and
most Vision-Flan benchmarks, with MMB-CN as the exception. These results
support adapting which regions are sampled over training beyond choosing
their overall mixture. The comparison matches compute budgets rather than
update counts, so the evidence concerns the complete allocation policy under
the cap rather than sample ordering in isolation.

\begin{table*}[t]
    \centering
    \caption{\textbf{Initial, average, and state-dependent region mixtures.}
    LLaVA-v1.5-7B with full-parameter fine-tuning. Each evaluated training run
    uses the default compute cap; Average-mixture static additionally
    uses a prior DOVAS run as described in Appendix~\ref{app:average_mixture}.
    DOVAS-Static and DOVAS values are reproduced from
    Tables~\ref{tab:main_results_llava665k} and
    \ref{tab:main_results_visionflan186k}. Rel. uses the corresponding
    dataset's Full Data baseline and reports the mean benchmark-wise ratio
    as a percentage.}
    \label{tab:average_mixture_ablation}
    \setlength{\tabcolsep}{3.2pt}
    \renewcommand{\arraystretch}{1.08}
    \resizebox{\textwidth}{!}{%
    \begin{tabular}{l*{11}{c}}
        \toprule
        Allocation & VQAv2 & GQA & LLaVA-W & SQA-I & TextVQA & MME-P &
        MMB-EN & MMB-CN & POPE & MM-Vet & Rel. \\
        \midrule
        \multicolumn{12}{c}{\textit{LLaVA-665K}} \\
        DOVAS-Static (initial mixture) & 76.9 & 62.4 & 65.9 & 66.1 & 57.9 & 1497.6 & 63.1 & 56.6 & 84.0 & 31.3 & 99.1\% \\
        Average-mixture static & 76.7 & 61.8 & 67.3 & 65.5 & 58.3 & 1501.7 & 63.5 & 57.9 & 86.1 & 30.6 & 99.5\% \\
        DOVAS (state-dependent) & 78.9 & 63.0 & 69.2 & 65.8 & 59.4 & 1511.1 & 65.2 & 59.3 & 86.7 & 30.7 & 101.1\% \\
        \midrule
        \multicolumn{12}{c}{\textit{Vision-Flan-186K}} \\
        DOVAS-Static (initial mixture) & 74.2 & 51.5 & 42.8 & 60.9 & 43.5 & 1356.1 & 57.9 & 55.1 & 91.5 & 30.6 & 106.9\% \\
        Average-mixture static & 74.4 & 51.4 & 43.7 & 61.3 & 44.2 & 1342.9 & 59.7 & 55.9 & 92.4 & 30.5 & 107.8\% \\
        DOVAS (state-dependent) & 76.5 & 52.0 & 44.5 & 61.7 & 45.1 & 1378.1 & 61.1 & 55.7 & 94.0 & 31.4 & 109.7\% \\
        \bottomrule
    \end{tabular}%
    }
\end{table*}

\subsection{Contribution of Optimizer-Aligned Utility Estimation}
\label{app:optimizer_alignment_ablation}

Table~\ref{tab:optimizer_alignment_ablation} isolates the update vector used
to score each region. Both variants retain the same fixed evidence regions,
A/V/S proxy pools and objectives, regional probe construction, initial
distribution, refresh interval, cross-region standardization, EMA smoothing,
and softmax temperature. The \emph{Raw-gradient dynamic} control replaces the
virtual optimizer update $u_b^{(q)}$ in Equation~\ref{eq:regional_utilities}
with the regional training gradient $g_b^{(q)}$:
\begin{equation}
    A_{b,\mathrm{raw}}^{(q)}=\langle g_b^{(q)},g_a^{(q)}\rangle,
    \quad
    V_{b,\mathrm{raw}}^{(q)}=\langle g_b^{(q)},g_v^{(q)}\rangle,
    \quad
    S_{b,\mathrm{raw}}^{(q)}=\langle g_b^{(q)},g_s^{(q)}\rangle.
    \label{eq:raw_gradient_ablation}
\end{equation}
These scores undergo the same calibration and allocation steps as DOVAS.
Parameter training uses the same optimizer in both variants; only the
utility estimator changes. This contrast tests the complete optimizer
transformation used by DOVAS, including its state and parameter-group
scaling, rather than attributing any difference to optimizer moments alone.
It complements the A/V/S ablation in
Table~\ref{tab:visual_metric_components}, which varies the objectives while
retaining optimizer-aligned estimation.

Both variants use the same initialization and the default online compute cap,
charging their selection costs under
Appendix~\ref{app:compute_accounting}. The raw-gradient control omits the
virtual-update arithmetic from selection. The comparison therefore matches
online compute budgets rather than the number of parameter updates.

DOVAS outperforms Raw-gradient dynamic in aggregate on both datasets, with
gains across most benchmarks. TextVQA on LLaVA-665K and SQA-I on
Vision-Flan-186K are the exceptions, where the raw-gradient control performs
slightly better.
This controlled ablation supports the benefit of using the
optimizer-transformed update to guide allocation beyond raw-gradient scoring.

\begin{table*}[t]
    \centering
    \caption{\textbf{Raw-gradient versus optimizer-aligned dynamic allocation.}
    LLaVA-v1.5-7B with full-parameter fine-tuning at the default online compute
    cap. Both variants use all A/V/S objectives and the
    same allocation rule; the regional update vector in the utility estimator
    changes. DOVAS values are reproduced from
    Tables~\ref{tab:main_results_llava665k} and
    \ref{tab:main_results_visionflan186k}. Rel. uses the corresponding
    dataset's Full Data baseline and reports the mean benchmark-wise ratio
    as a percentage.}
    \label{tab:optimizer_alignment_ablation}
    \setlength{\tabcolsep}{3.2pt}
    \renewcommand{\arraystretch}{1.08}
    \resizebox{\textwidth}{!}{%
    \begin{tabular}{l*{11}{c}}
        \toprule
        Utility estimator & VQAv2 & GQA & LLaVA-W & SQA-I & TextVQA & MME-P &
        MMB-EN & MMB-CN & POPE & MM-Vet & Rel. \\
        \midrule
        \multicolumn{12}{c}{\textit{LLaVA-665K}} \\
        Raw-gradient dynamic & 77.4 & 61.3 & 67.4 & 64.6 & 59.5 & 1504.9 & 64.9 & 58.7 & 85.5 & 30.1 & 99.7\% \\
        DOVAS (optimizer-aligned) & 78.9 & 63.0 & 69.2 & 65.8 & 59.4 & 1511.1 & 65.2 & 59.3 & 86.7 & 30.7 & 101.1\% \\
        \midrule
        \multicolumn{12}{c}{\textit{Vision-Flan-186K}} \\
        Raw-gradient dynamic & 75.4 & 51.1 & 42.3 & 61.8 & 44.7 & 1358.3 & 60.4 & 54.9 & 92.0 & 30.6 & 107.8\% \\
        DOVAS (optimizer-aligned) & 76.5 & 52.0 & 44.5 & 61.7 & 45.1 & 1378.1 & 61.1 & 55.7 & 94.0 & 31.4 & 109.7\% \\
        \bottomrule
    \end{tabular}%
    }
\end{table*}

\subsection{Repeatability across Training Seeds}
\label{app:training_repeatability}

Table~\ref{tab:training_repeatability} reports repeated runs of Random,
DOVAS-Static, and DOVAS on both training datasets.
The protocol varies the training seed while keeping the model initialization,
offline evidence partition, proxy pools, and training configuration fixed.
The same seed set is used across methods, and each run follows the default
online compute cap in Appendix~\ref{app:compute_accounting}. This comparison
measures variability due to stochastic training and sampling, conditional on
the fixed offline preparation. Each run's Rel. is normalized by the same
dataset-specific Full Data reference used in the main tables; the summary
reports the mean and sample standard deviation across runs.

DOVAS achieves the highest mean performance on both datasets and outperforms
both baselines for every matched seed. DOVAS-Static also consistently
outperforms Random. This ordering is preserved across the observed training
variation, supporting the repeatability of the relative performance gains
under the fixed offline preparation.

% Sample SD is computed across runs with ddof=1.
\begin{table*}[t]
    \centering
    \caption{\textbf{Repeatability across training seeds.}
    LLaVA-v1.5-7B with full-parameter fine-tuning under the default online
    compute cap. Entries report Rel. (\%); each dataset block contains
    individual runs and their mean $\pm$ sample standard deviation.
    Run indices correspond to matched training seeds across methods.
    Summary statistics are calculated from the listed runs and rounded to
    two decimal places.}
    \label{tab:training_repeatability}
    \setlength{\tabcolsep}{5pt}
    \renewcommand{\arraystretch}{1.08}
    \resizebox{\textwidth}{!}{%
    \begin{tabular}{l*{12}{c}}
        \toprule
        & \multicolumn{6}{c}{LLaVA-665K}
        & \multicolumn{6}{c}{Vision-Flan-186K} \\
        \cmidrule(lr){2-7}\cmidrule(lr){8-13}
        Method & Run 1 & Run 2 & Run 3 & Run 4 & Run 5 & Mean $\pm$ SD
        & Run 1 & Run 2 & Run 3 & Run 4 & Run 5 & Mean $\pm$ SD \\
        \midrule
        Random & 95.6 & 95.8 & 95.9 & 96.2 & 96.1 & $95.92 \pm 0.24$ & 96.4 & 96.4 & 96.1 & 96.2 & 96.9 & $96.40 \pm 0.31$ \\
        DOVAS-Static & 99.0 & 99.2 & 99.4 & 98.9 & 99.0 & $99.10 \pm 0.20$ & 106.6 & 107.4 & 106.8 & 106.8 & 106.9 & $106.90 \pm 0.30$ \\
        \rowcolor{gray!15}
        DOVAS & 101.3 & 100.8 & 101.3 & 101.1 & 101.0 & $101.10 \pm 0.21$ & 109.7 & 109.7 & 109.4 & 110.1 & 109.6 & $109.70 \pm 0.25$ \\
        \bottomrule
    \end{tabular}%
    }
\end{table*}

\begin{figure*}[h]
    \centering
    \begin{subfigure}[t]{0.325\textwidth}
        \centering
        \includegraphics[width=\linewidth]
        {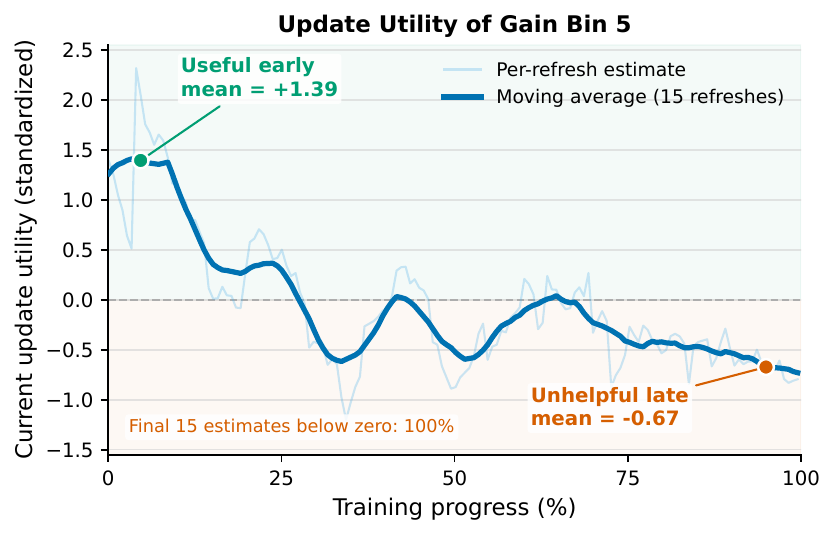}
        \caption{High-evidence region (Bin 5).}
        \label{fig:gain_bin_5_trajectory}
    \end{subfigure}\hfill
    \begin{subfigure}[t]{0.325\textwidth}
        \centering
        \includegraphics[width=\linewidth]
        {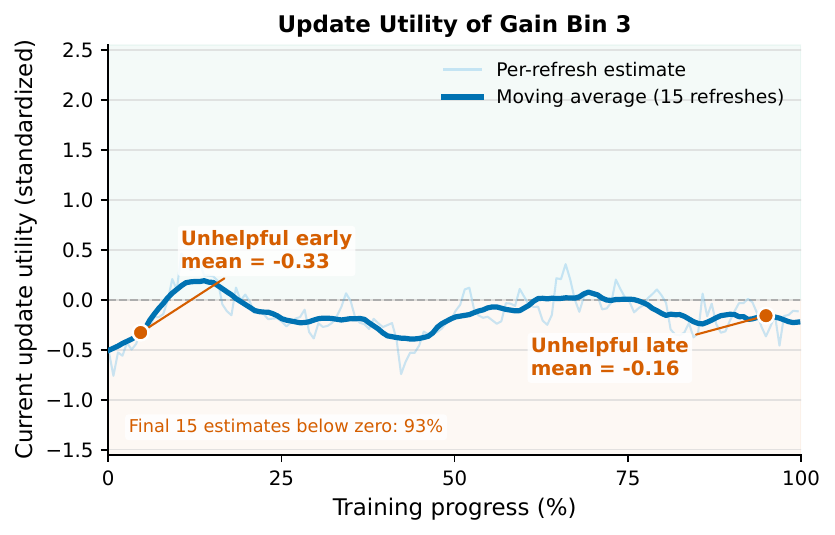}
        \caption{Intermediate-evidence region (Bin 3).}
        \label{fig:gain_bin_3_trajectory}
    \end{subfigure}\hfill
    \begin{subfigure}[t]{0.325\textwidth}
        \centering
        \includegraphics[width=\linewidth]
        {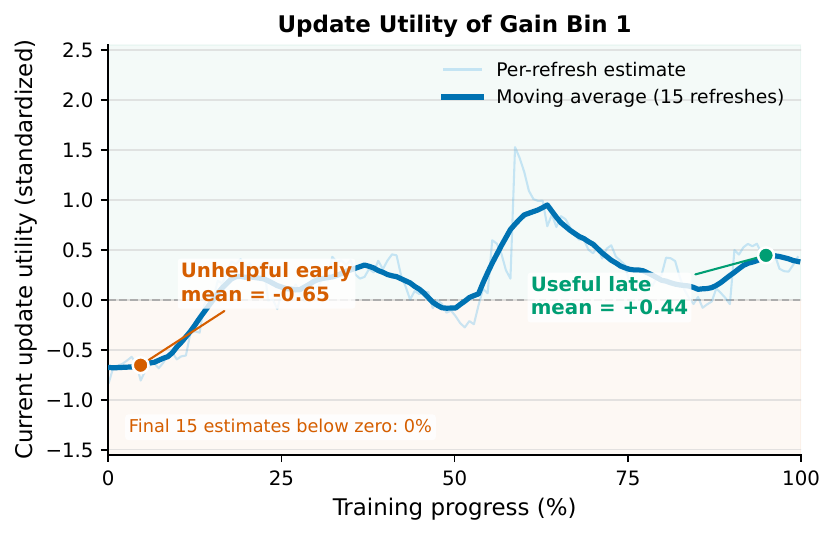}
        \caption{Low-evidence region (Bin 1).}
        \label{fig:gain_bin_1_trajectory}
    \end{subfigure}
    \caption{Evolution of optimizer-aligned update utility for representative
    evidence regions during training. The light curve shows the utility
    estimated at each refresh, and the dark curve shows its moving average.
    Utilities are standardized across regions; negative values indicate
    below-reference relative utility, not necessarily harmful updates.
    The trajectories show changing relative allocation preferences while
    region membership remains fixed.}
    \label{fig:gain_bin_trajectories}
\end{figure*}

\section{Qualitative Analysis}
\label{app:qualitative_analysis}

We visualize the optimizer-aligned utility trajectories of three representative
evidence regions in Figure~\ref{fig:gain_bin_trajectories}. The regions are
constructed before target-model training and remain fixed, so the changes in
their utilities reflect the evolving model and optimizer states rather than a
change in region membership.

The high-evidence region (Bin 5) has higher relative utility early in training
and lower relative utility later. The low-evidence region (Bin 1) shows the
opposite tendency, while the intermediate-evidence region (Bin 3) varies less
across the observed trajectory. These observations motivate reassessing the
allocation of fixed regions as training progresses.

The trajectories do not establish that a region has been fully learned or
that later updates teach more specialized capabilities. They describe
relative preferences under the measured proxy objectives, rather than an
absolute ranking of data quality or a causal account of capability acquisition.

\section{Representative Samples across Evidence Regions}

Figures~\ref{fig:bin5_representative_samples}--
\ref{fig:bin1_representative_samples} present representative training examples
from the three regions analyzed above. Each image is paired with its instruction
and reference response. The examples illustrate how the fixed offline
partition separates samples with different levels of visual evidence while
retaining diverse tasks, including recognition, spatial reasoning, counting,
attributes, and text understanding.

\newcommand{\representativesample}[4]{%
    \noindent
    \begin{minipage}[c][0.13\textheight][c]{0.27\textwidth}
        \centering
        \includegraphics[width=\linewidth,height=0.118\textheight,
        keepaspectratio]{#2}
    \end{minipage}\hfill
    \begin{minipage}[c][0.13\textheight][c]{0.69\textwidth}
        \raggedright\small
        \textbf{#1}\\[2pt]
        \textbf{Instruction.} #3\\[2pt]
        \textbf{Reference response.} #4
    \end{minipage}\par
}

\clearpage
\begin{figure}[p]
    \centering
    \representativesample{B5-1}{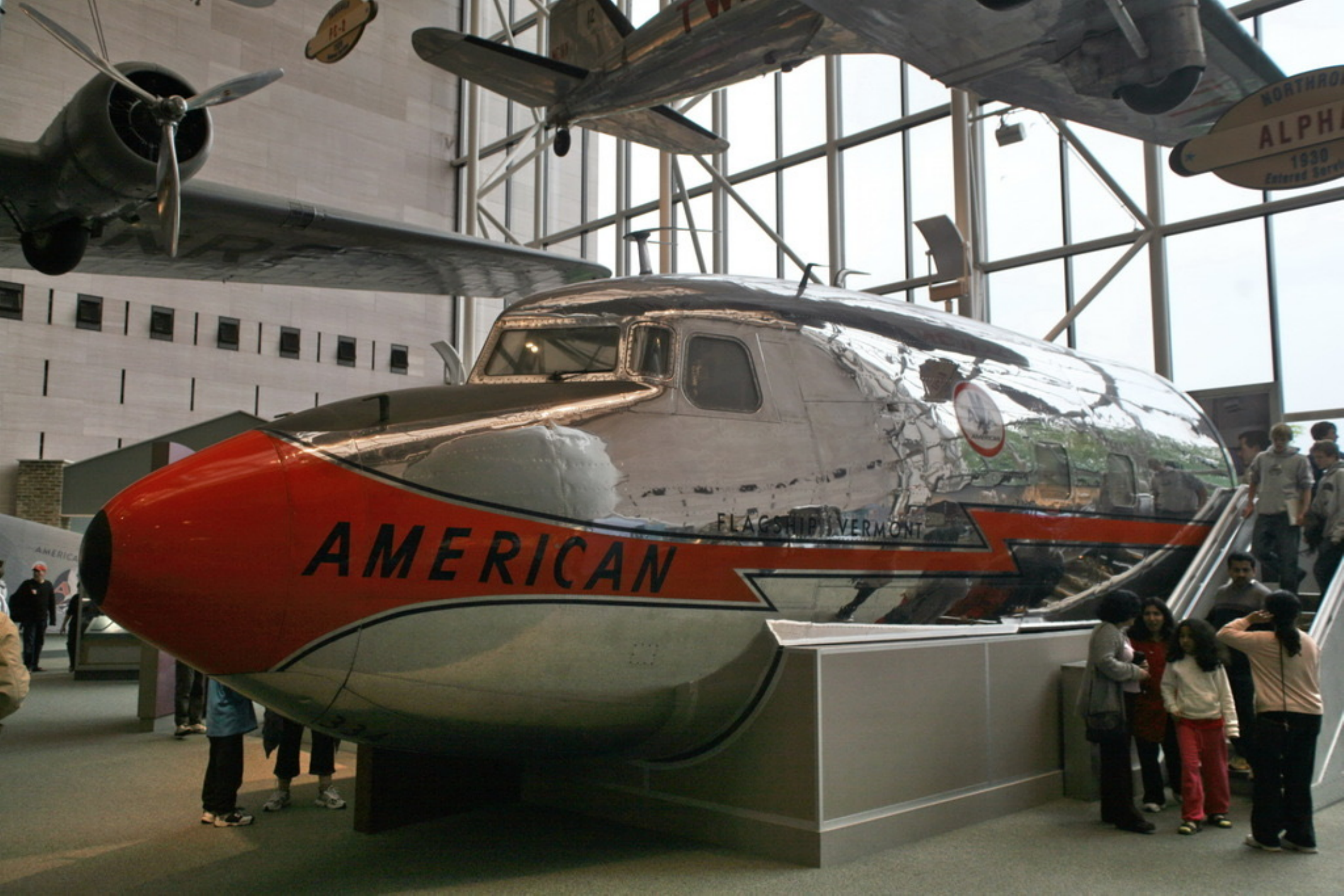}
    {Provide a one-sentence caption for the provided image. Reference OCR
    token: ALPH, AMERICAN.}
    {A silver plane that says American is on display in a museum.}
    \representativesample{B5-2}{}
    {How many people are in the image?}
    {There are four people in the image---a woman standing next to three other
    people.}
    \representativesample{B5-3}{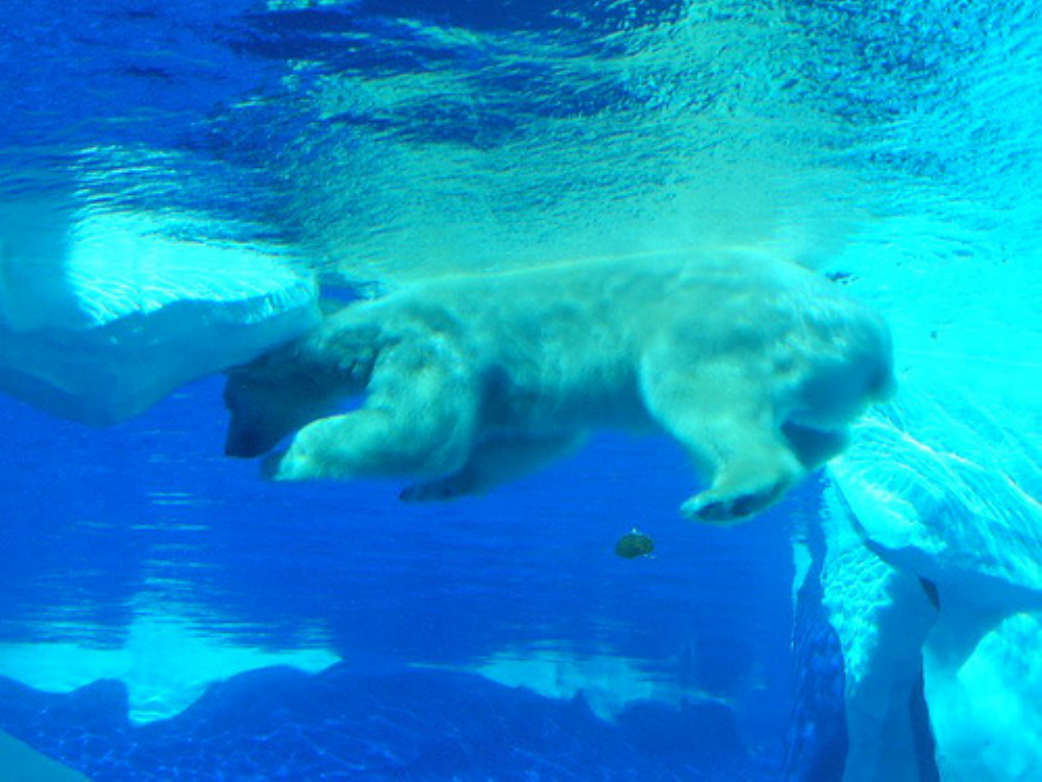}
    {What kind of animal is it?}
    {Polar bear.}
    \representativesample{B5-4}{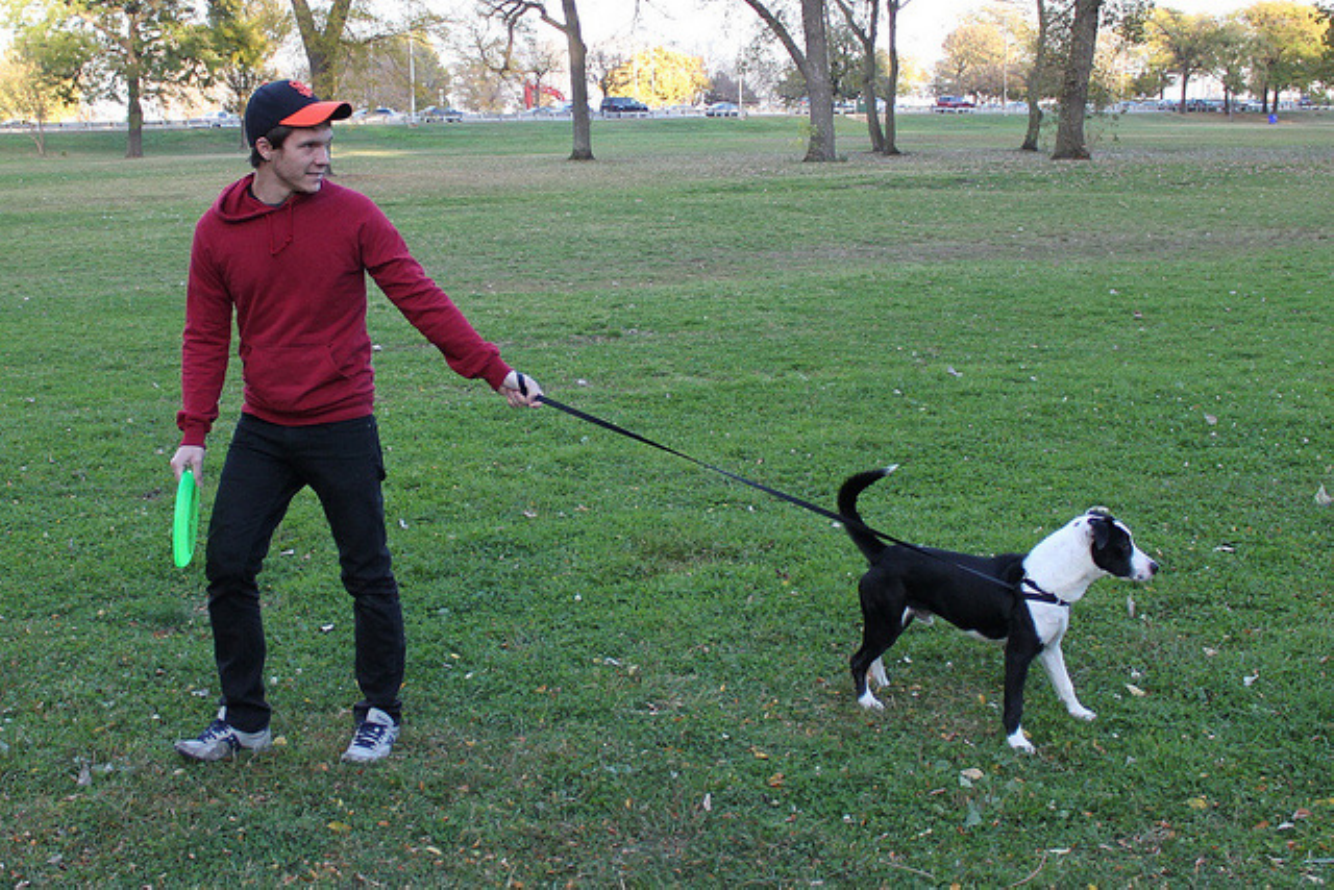}
    {What is the man holding in his right hand?}
    {Frisbee.}
    \representativesample{B5-5}{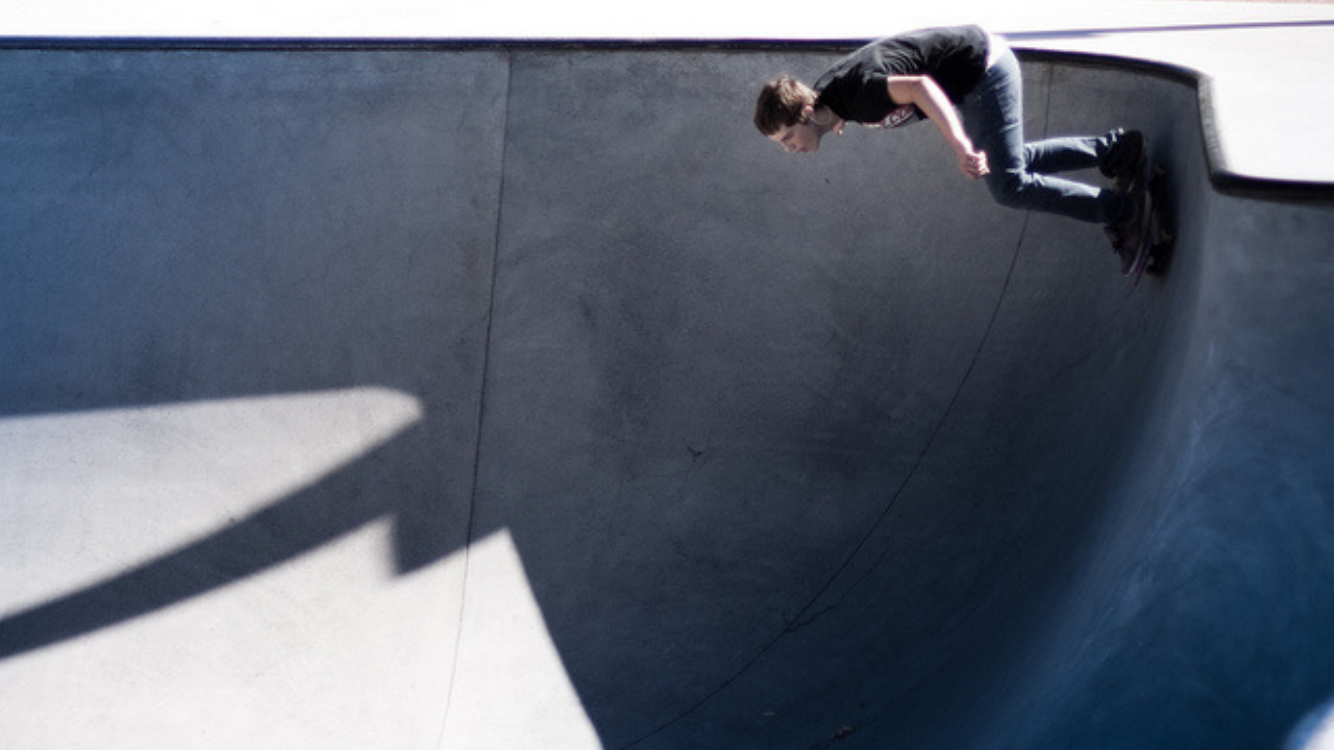}
    {Is this person wearing any safety gear?}
    {No.}
    \caption{Representative samples from the high-evidence region (Bin 5).
    The corresponding region has above-reference standardized utility early
    in training; the trajectory does not measure each example's utility.}
    \label{fig:bin5_representative_samples}
\end{figure}

\clearpage
\begin{figure}[p]
    \centering
    \representativesample{B3-1}{}
    {What color is the plate the pizza is on?}
    {White.}
    \representativesample{B3-2}{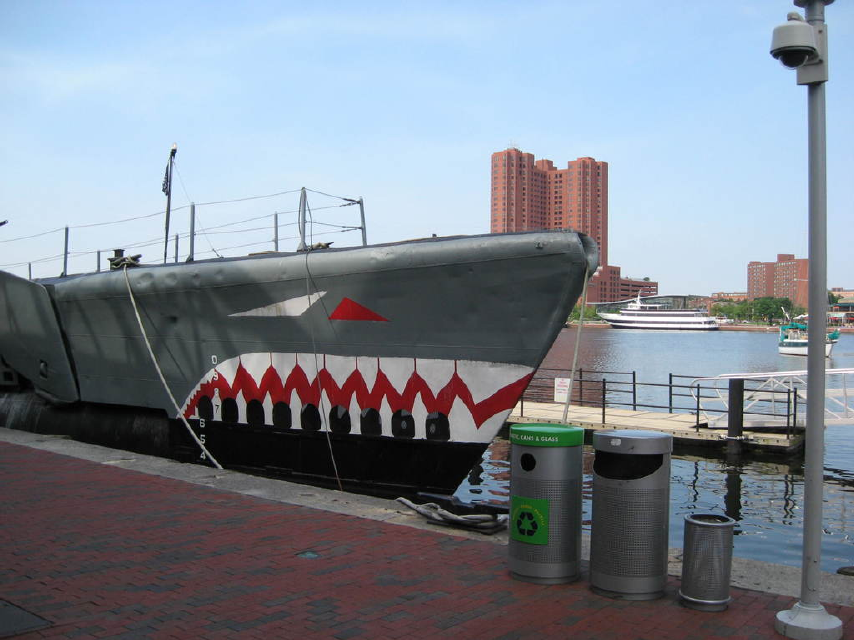}
    {Provide a one-sentence caption for the provided image.}
    {A submarine with a shark face painted on it is docked next to a recycling
    bin and two trash cans.}
    \representativesample{B3-3}{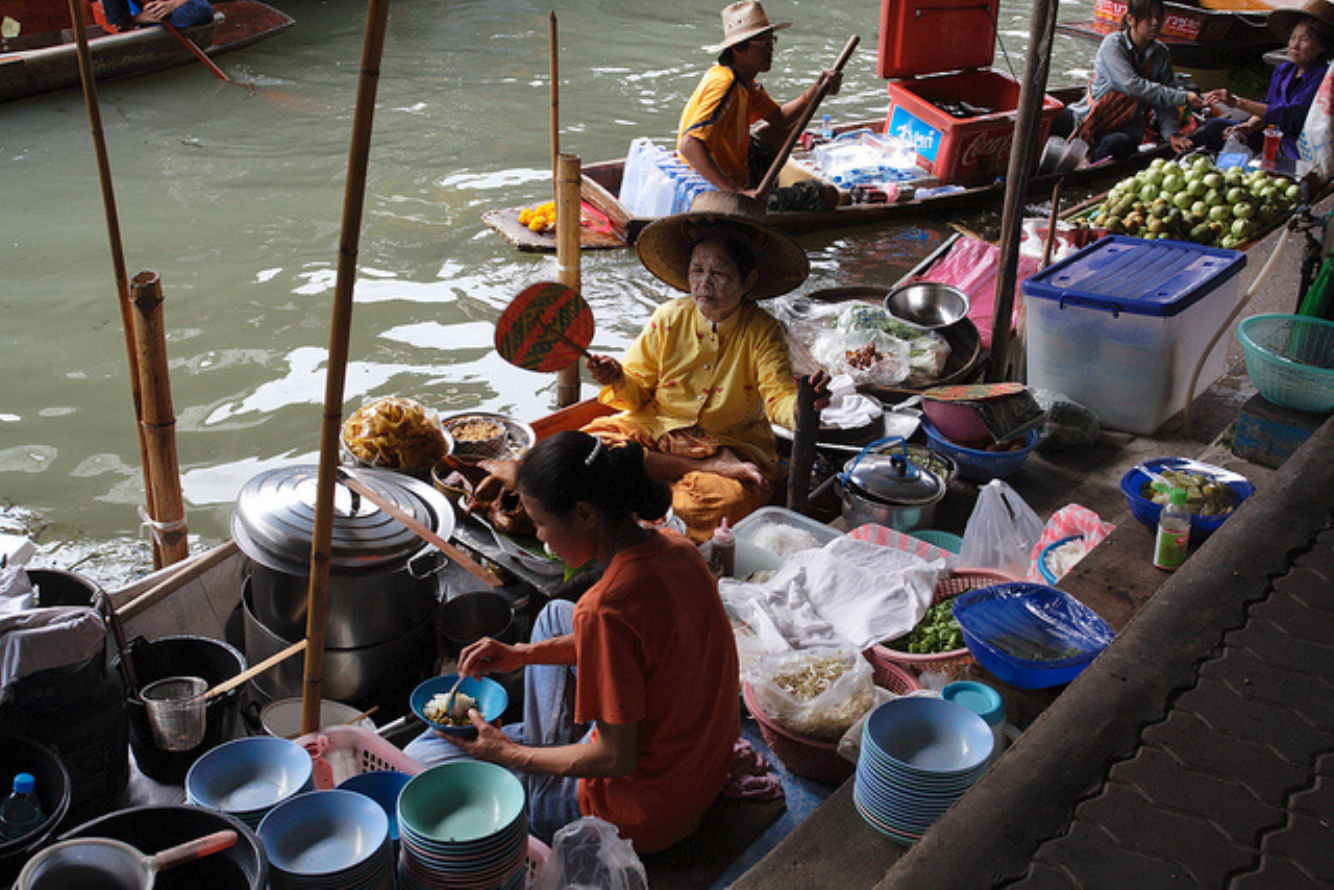}
    {Why are they cooking on a boat? A. feed fish; B. no room; C. tastes
    better; D. it is home.}
    {D.}
    \representativesample{B3-4}{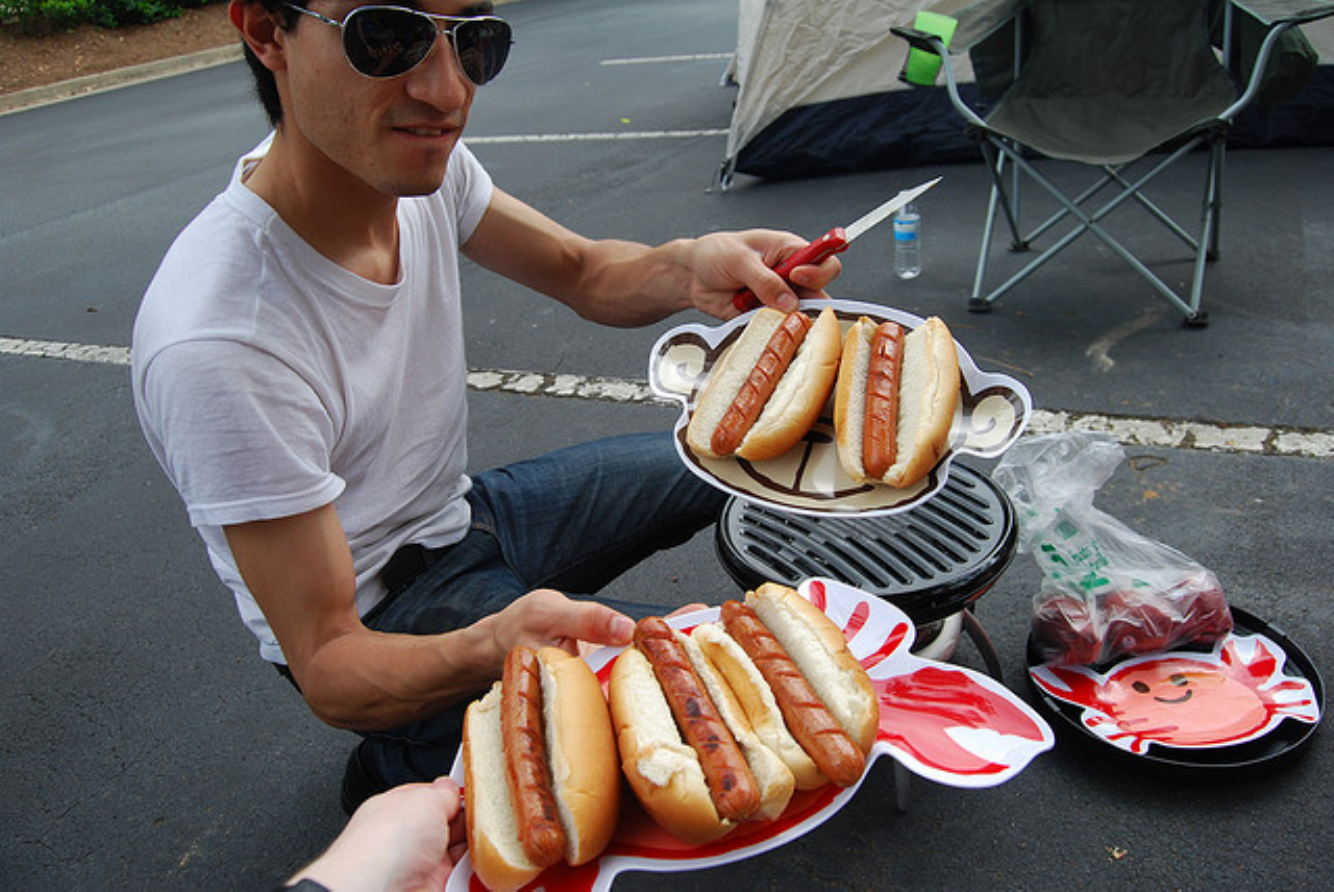}
    {How many hotdogs are on the plates held by the man?}
    {There are five hotdogs on the plates held by the man.}
    \representativesample{B3-5}{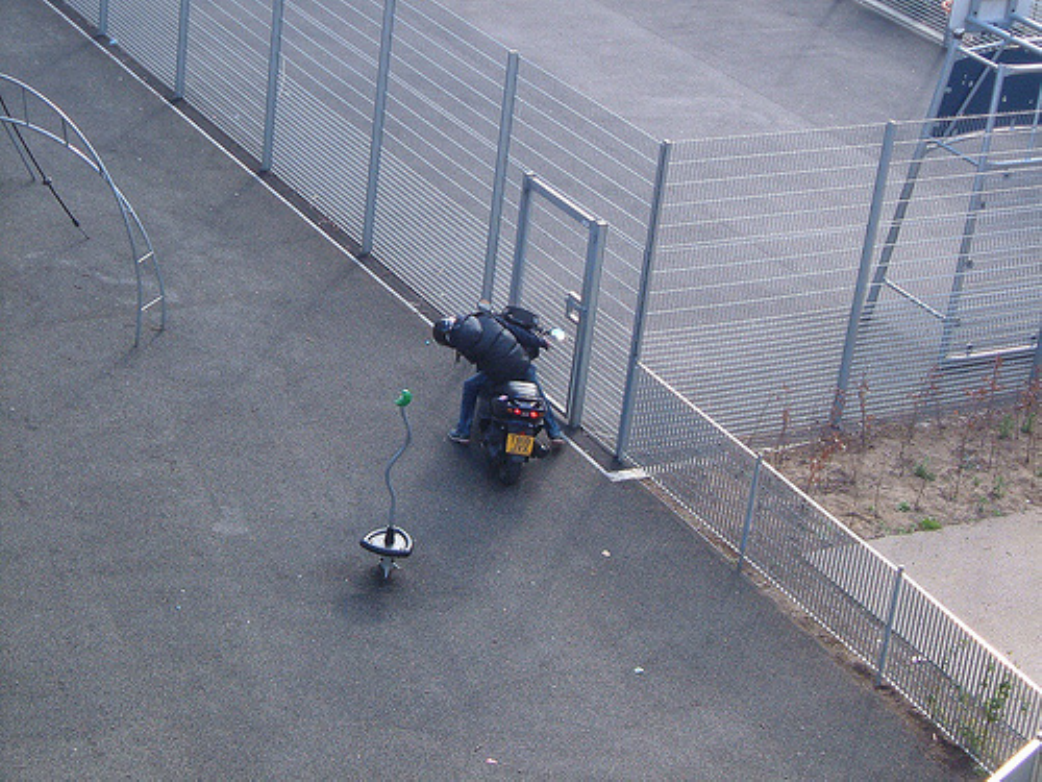}
    {What is the person to the left of the fence wearing?}
    {Helmet.}
    \caption{Representative samples from the intermediate-evidence region
    (Bin 3). The corresponding region has relatively stable standardized
    utility over the observed training trajectory.}
    \label{fig:bin3_representative_samples}
\end{figure}

\clearpage
\begin{figure}[p]
    \centering
    \representativesample{B1-1}{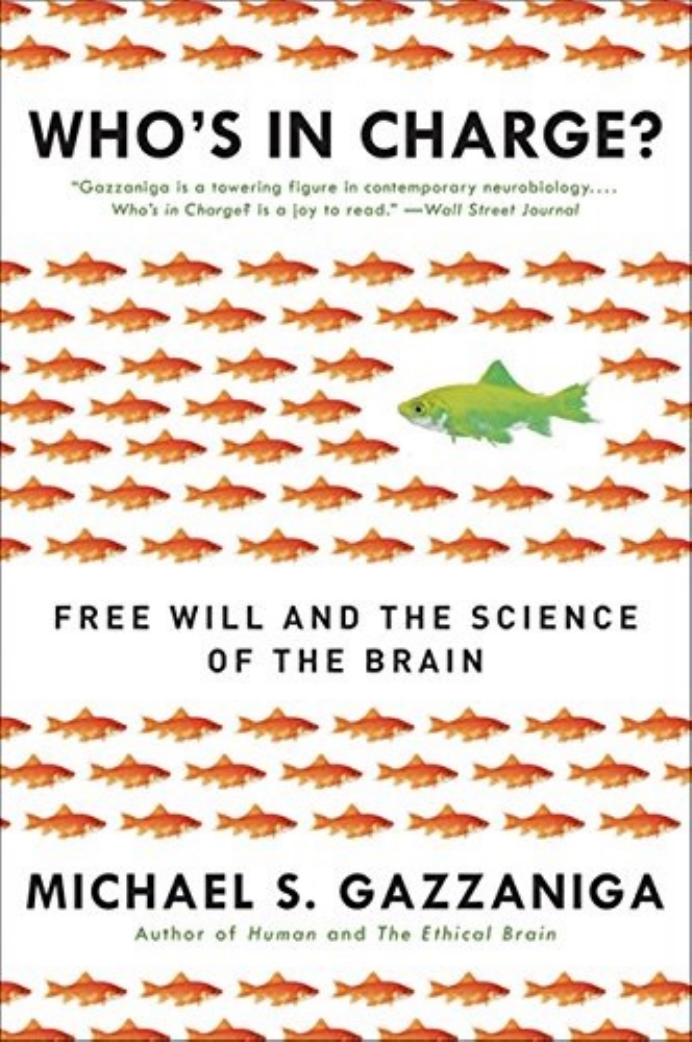}
    {Who wrote this book?}
    {Michael S. Gazzaniga.}
    \representativesample{B1-2}{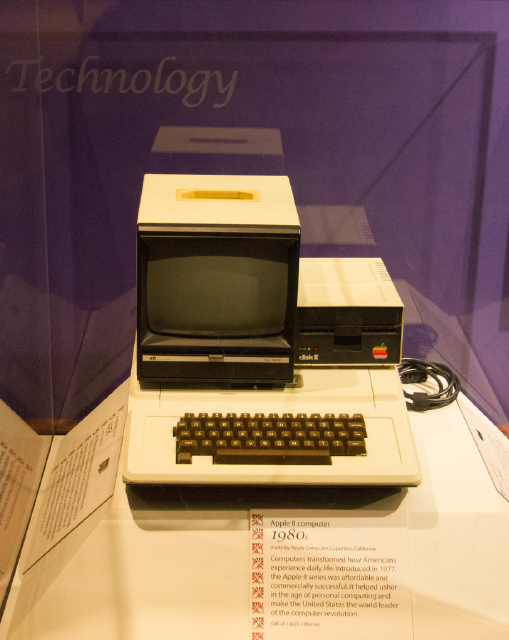}
    {Provide a one-sentence caption for the provided image. Reference OCR
    token: Technology, computer, 1980.}
    {An old Apple II computer from the 1980s with a purple background that says
    Technology on it.}
    \representativesample{B1-3}{}
    {What color are the leaves?}
    {Yellow.}
    \representativesample{B1-4}{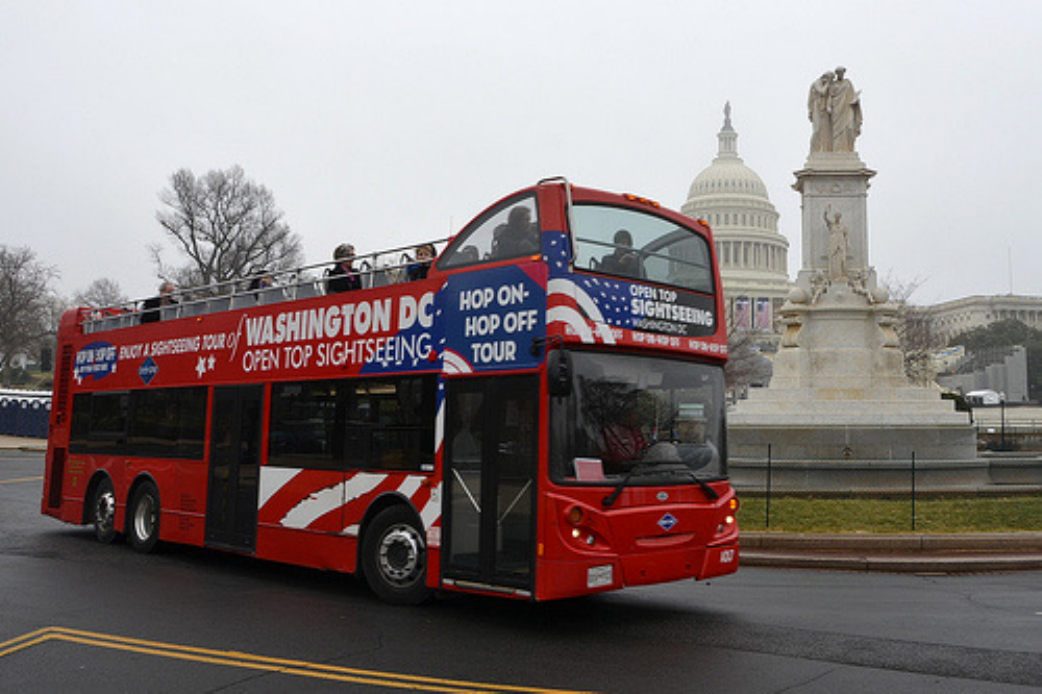}
    {Is that a truck or a bus?}
    {Bus.}
    \representativesample{B1-5}{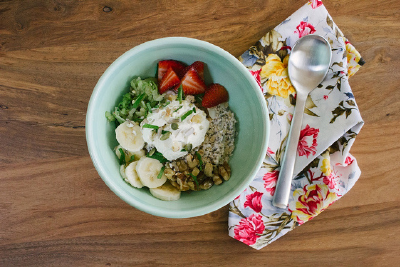}
    {What utensil is to the right of the bowl?}
    {Spoon.}
    \caption{Representative samples from the low-evidence region (Bin 1).
    The corresponding region's standardized utility increases during training;
    these examples illustrate its contents without establishing which
    capabilities cause that change.}
    \label{fig:bin1_representative_samples}
\end{figure}